\documentclass{article} %
\usepackage{iclr2027_conference,times}
\usepackage[T1]{fontenc}
\usepackage{microtype}
\usepackage{graphicx}
\usepackage{caption}
\usepackage{placeins}
\usepackage{booktabs}
\usepackage{xcolor}
\usepackage{colortbl}
\usepackage{multirow}
\usepackage{arydshln}
\usepackage{tabularx}
\usepackage{wrapfig}
\usepackage{float}
\usepackage{algorithm}
\usepackage{algpseudocode}
\algrenewcommand{\algorithmicrequire}{\textbf{Input:}}
\algrenewcommand{\algorithmicensure}{\textbf{Output:}}
\usepackage{pgfplots}
\pgfplotsset{compat=1.18}

\definecolor{lightmemgptgray}{RGB}{245,246,248}
\definecolor{lightmemqwenlav}{RGB}{244,240,252}
\definecolor{gptgray}{RGB}{245,246,248}
\definecolor{gptbar}{RGB}{230,232,236}
\definecolor{mygray}{RGB}{245,246,248}
\definecolor{qwenlav}{RGB}{244,240,252}
\definecolor{qwenbar}{RGB}{228,220,246}
\definecolor{glmblue}{RGB}{235,242,250}
\definecolor{glmbar}{RGB}{220,232,246}
\definecolor{kimipeach}{RGB}{250,242,238}
\definecolor{kimibar}{RGB}{244,226,216}

\newcommand{\qwenlogo}{\raisebox{-1.2pt}{\includegraphics[height=7.5pt]{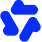}}\ \textbf{Qwen}}
\newcommand{\zhipulogo}{\raisebox{-1.2pt}{\includegraphics[height=7.5pt]{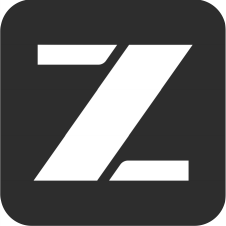}}\ \textbf{GLM}}
\newcommand{\kimilogo}{\raisebox{-1.2pt}{\includegraphics[height=7.5pt]{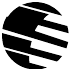}}\ \textbf{Moonshot}}
\newcommand{\ours}{FlashMem}
\usepackage{tcolorbox}
\tcbuselibrary{skins,breakable}
\tcbset{memoryobservation/.style={
    unbreakable,
    enhanced,
    before skip=3pt,
    after skip=3pt,
    top=2pt,
    bottom=2pt,
    left=3pt,
    right=3pt,
    pad at break=1pt,
    bottomsep at break=0pt,
    colback=gray!10,
    colframe=black,
    boxrule=1.1pt,
    sharp corners,
    fontupper=\itshape,
    colbacktitle=gray!10,
    coltitle=black,
    fonttitle=\bfseries\upshape,
    attach title to upper,
    after title={\hspace{0.5em}}
}}
\newtcolorbox[auto counter]{findingbox}{
    memoryobservation,
    title={Finding \thetcbcounter.}
}

\newtcolorbox{promptbox}{
    breakable,
    enhanced,
    before skip=6pt,
    after skip=6pt,
    top=4pt,
    bottom=4pt,
    left=6pt,
    right=6pt,
    pad at break=1pt,
    bottomsep at break=0pt,
    colback=gray!5,
    colframe=gray!60,
    boxrule=0.6pt,
    sharp corners,
    fontupper=\ttfamily\small,
}

\usepackage{amsmath,amsfonts,bm}

\def\eqref#1{equation~\ref{#1}}

\def\1{\bm{1}}

\DeclareMathAlphabet{\mathsfit}{\encodingdefault}{\sfdefault}{m}{sl}
\SetMathAlphabet{\mathsfit}{bold}{\encodingdefault}{\sfdefault}{bx}{n}

\usepackage{fontawesome5}
\usepackage{hyperref}
\usepackage{url}

\newcommand{\organizationmark}[2]{%
  \raisebox{-0.15\height}[0pt][0pt]{%
    \includegraphics[height=15pt]{#1}}\enspace{\sffamily\small\bfseries #2}%
}
\fancypagestyle{flashmemfirst}{%
  \fancyhead[L]{%
    \organizationmark{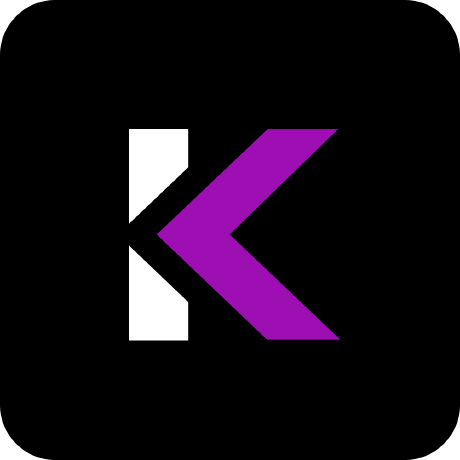}{KVCache.AI}%
    \qquad
    \organizationmark{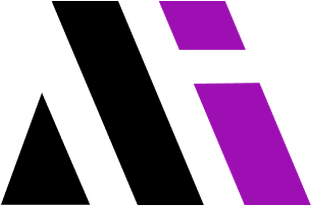}{MADSys}}%
  \fancyhead[R]{Preprint}%
}

\title{FlashMEM: Bridging Agent Memory and Efficient LLM Inference}

\newcommand{\correspondingauthor}{\textsuperscript{\textdagger}}

\author{%
\textbf{Huanming Shen\thanks{Equal contribution.\quad
\correspondingauthor{}Corresponding author.}\hspace{0.35em},
Mengyao Xu\footnotemark[1]\hspace{0.35em}, Jiahao Wang, Yifan Zhang, Hongtao Chen}\\
\textbf{Chen Lin, Peilin LI, Ziwei Yuan, Yongwei Wu,
Mingxing Zhang\correspondingauthor{}}%
}

\hypersetup{
    pdftitle={FlashMEM: Bridging Agent Memory and Efficient LLM Inference},
    pdfauthor={Huanming Shen, Mengyao Xu, Jiahao Wang, Yifan Zhang, Hongtao Chen, Chen Lin, Peilin LI, Ziwei Yuan, Yongwei Wu, Mingxing Zhang},
}

\iclrfinalcopy
\begin{document}

\maketitle
\thispagestyle{flashmemfirst}

\begin{abstract}

LLM agents increasingly face long-horizon tasks requiring sustained reasoning over extended interaction histories. 
What agents need to remember depends on what they will be asked, yet memory must be constructed well in advance. To accommodate diverse future queries, existing systems tend to preserve increasingly rich memories, driving up both construction and inference costs.
However, preserving access to historical information does not require retaining all of it in constructed memory. Building on this insight, we introduce \ours{}, a framework that co-designs agent memory and LLM serving. Its memory organization provides readily usable context while guiding on-demand access to original evidence. At the serving level, we observe that memory workloads repeatedly process the same text segments under varying prompt compositions, exposing substantial opportunities for computation reuse beyond shared prefixes. The serving engine exploits this property through efficient KV reuse, accelerating both the proposed and existing memory pipelines. Across \textit{LoCoMo}, \textit{LME-S}, and \textit{HaluMem}, \ours{} achieves performance improvements of 10.9\%, 33.1\%, and 62.3\%, respectively, while reducing inference costs by 93.4\%, 91.1\%, and 83.2\%. Compared with state-of-the-art PIC methods, \ours{} reduces time to first token (TTFT) by 30.2\%, while requiring 84.6\% less persistent KV storage than RAG with PIC.
Our full code and results will be released at \href{https://github.com/kvcache-ai/FlashMEM}{%
  \mbox{\faGithub\enspace\texttt{github.com/kvcache-ai/FlashMEM}}}.

\end{abstract}

\begingroup
\raggedbottom
\setlength{\textfloatsep}{8pt plus 2pt minus 2pt}
\setlength{\floatsep}{8pt plus 2pt minus 2pt}
\setlength{\intextsep}{6pt plus 2pt minus 2pt}
\captionsetup[figure]{font=small}

\section{Introduction}
\label{sec:introduction}

Recent advances in large language models (LLMs) have enabled 
agents to tackle increasingly complex tasks that require 
sustained reasoning across interactions
~\citep{openai2023gpt4,grattafiori2024llama3,qwen3technicalreport2025}. However, relevant information often
becomes dispersed across increasingly lengthy and redundant 
interaction histories~\citep{liu2026simplemem,hu2025memorysurvey}, which hinders the effective information utilization and exacerbates the lost-in-the-middle effect~\citep{liu2024lostmiddle}. 
Existing systems address these challenges by organizing past interactions into memory representations that facilitate 
future reasoning~\citep{packer2023memgpt,zhong2024memorybank,wang2024ai,xu2025amem,chhikara2025mem0}.
Despite differences in memory representation and management, these systems generally operate in two phases: 1) \textbf{construction}, which builds memory from interaction histories, and 2) \textbf{inference}, which retrieves and utilizes memory 
to answer queries.

Since memory is constructed before queries arrive, systems must decide
what to retain without knowing which details will be needed at
inference~\citep{zhu2026tiermem}. 
To accommodate diverse future queries, existing systems tend to preserve rich memories~\citep{chhikara2025mem0,yue2026memt,kang2025memoryos}, investing substantial computation in extracting information before it is needed. Yet substantial computation may be spent processing redundant or noisy information that contributes little to answering subsequent queries~\citep{fang2026lightmem,maharana2024locomo}. 
Moreover, some methods even produce memory stores larger than the RAG corpus, while lengthy retrieved contexts can make inference serving more expensive~\citep{he2026memorytax}. As Figure~\ref{fig:locomo-quality-cost-overview} shows, higher memory construction and inference costs do not necessarily translate into better answer quality.
These observations lead us to reconsider first question: \emph{What should memory construction actually accomplish?}

\begin{wrapfigure}{R}{0.44\textwidth}
  \vspace{-9pt}
  \centering
  \includegraphics[width=\linewidth]{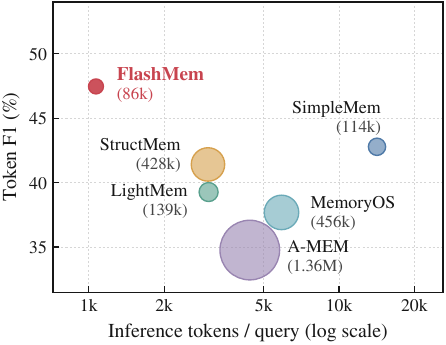}
  \captionsetup{font=small,skip=4pt,justification=justified,margin=0pt,singlelinecheck=false}
  \caption{\textbf{Agent quality--cost Pareto frontier on LoCoMo.}
  Results use Qwen3-8B. Inference cost includes retrieval and answering;
  bubble area and parenthetical labels show construction cost. All costs
  count full input (including system prompts) and output tokens.}
  \label{fig:locomo-quality-cost-overview}
  \vspace{-9pt}
\end{wrapfigure}

Beyond the amount of information processed, the efficiency of an agent memory system also depends on how its LLM calls are executed~\citep{huang2026harness,zhou2026agentnative}, while practical deployment requires timely responses and efficient memory maintenance as interaction histories grow~\citep{xu2026agentmesh,omri2026agentmemory}. Recent work has explored efficient LLM execution by exploiting the structure of agent workflows~\citep{bai-eisner-2026-accelerating,wadlom2026helium}. However, these approaches require existing agent workflows to be explicitly restructured or expressed through dedicated orchestration interfaces, rather than providing transparent optimizations for existing pipelines. Moreover, the recurring computation specific to memory construction and inference remains underexplored.
\emph{This raises our second question: How can LLM serving be better tailored to agent memory workloads?}

To study these questions, we revisit the role of memory and the characteristics of memory workloads. Our key insight is that memory need not contain every detail an agent may later need; it only needs to make those details accessible. Since it is difficult to anticipate what future queries will require, construction can therefore focus on organizing historical information into summaries and linking them to their original sources. At inference, these summaries provide readily usable context for reasoning while guiding access to original evidence for query-specific details.

Our workload analysis shows that much of the LLM input in both phases comes from existing interaction histories and memory. During construction, different memory operations may use the same historical segments or intermediate outputs. During inference, although future queries are unknown, much of the content they will retrieve is already available and may recur across queries. Such content can recur at different positions across prompts, motivating the use of position-independent KV caching (PIC) to enable reuse beyond shared prefixes. However, PIC introduces additional online selection and recomputation costs, while reuse across queries requires KV states to persist as interaction histories grow.

We introduce FlashMem, an agent memory system that co-design memory representation and KV cache reuse. FlashMem constructs memory in a single pass, linking each summary to its original sources to provide context for reasoning and guide the retrieval of relevant passages. Meanwhile, we develop an efficient PIC algorithm that reduces the overhead of selecting tokens for recomputation. FlashMem further reduces persistent KV storage by retaining KV states for constructed memory rather than the full interaction history. Our contributions are as follows:

\begingroup
\setlength{\leftmargini}{1em}
\setlength{\topsep}{4pt}
\setlength{\partopsep}{0pt}
\setlength{\itemsep}{3pt}
\setlength{\parsep}{0pt}
\begin{itemize}
\item We distinguish what memory retains from what an agent can access.
Constructed memory provides context for reasoning and guides the retrieval of details from the original history.
This design also allows persistent KV storage to be limited to constructed memory.

\item We introduce \ours{}, which constructs memory in a single pass and uses retrieved memory to locate relevant passages in the original history.
With Qwen3-8B, it achieves relative performance gains of \textbf{10.9\%/33.1\%/62.3\%} over the best baseline on LoCoMo/LongMemEval-S/HaluMem.
Relative to SimpleMem, it reduces construction and inference costs by \textbf{57.2\%} and \textbf{93.4\%}.

\item We develop an efficient PIC algorithm that reduces token selection overhead and integrate it into a KV reuse pipeline for both memory construction and inference.
At 30\% recomputation, it reduces TTFT by 30.2\%/41.0\%/31.4\% across three models compared with existing baselines.
Integrated with \ours{}, it achieves a 2.71$\times$ speedup in median TTFT.
The same pipeline can also be applied to five existing agent memory systems, achieving 2.59$\times$ speedups.
\end{itemize}
\endgroup

\section{Related Work}
\label{sec:related-work}

\textbf{Agent memory.}
Agent memory retains and organizes past interactions outside an LLM's active
context for later retrieval and reasoning~\citep{xu2025amem,fang2026lightmem}.
Mem0 extracts facts, while StructMem preserves event-level bindings and
cross-event relations~\citep{chhikara2025mem0,xu2026structmem}.
A-MEM enriches and links notes, and MemoryOS consolidates information across
memory tiers; these structures support recall but require repeated model
processing during insertion and updates~\citep{xu2025amem,kang2025memoryos}.
LightMem filters dialogue, groups related content, and defers long-term
updates to reduce construction overhead~\citep{fang2026lightmem}.
SimpleMem combines structured compression and recursive consolidation with
query-specific retrieval planning~\citep{liu2026simplemem}.
ReadAgent reopens source pages, and xMemory expands toward episodes and raw
messages, preserving access to details beyond compact
records~\citep{lee2024readagent,hu2026xmemory}. However, recent studies increasingly question whether expensive memory
construction is necessary for conversational memory~\citep{zhou2026reproducinglightmem,li2026refind,wang2026memdelta,xu2026chainofmemory}.

\textbf{Position-independent caching.}
PIC enables chunk-level KV reuse across requests despite changes in a
chunk's prefix or position~\citep{hu2025epic}.
In retrieval-augmented generation, this avoids re-encoding recurring passages,
but independently cached states lack cross-chunk interactions.
CacheBlend progressively selects tokens for recomputation using KV
deviations~\citep{yao2025cacheblend}; EPIC's LegoLink recomputes chunk-initial
tokens to mitigate attention sinks from independent encoding~\citep{hu2025epic}.
FusionRAG precomputes cross-attention with similar chunks offline and uses
target-model query attention for recomputation
selection~\citep{wang2026fusionrag}.
Recent work extends reuse to agent pipelines: KVCOMM estimates prefix-induced
offsets from cached anchors to share overlapping context across
agents~\citep{ye2025kvcomm}, while RelayCaching reuses upstream decoding states
during downstream prefill with selective contextual
correction~\citep{geng2026relaycaching}.
In long-term agent memory, however, histories are long and constructed summaries
often remain comparable in length, so directly applying RAG PIC can incur
substantial persistent KV storage.

\section{Preliminary}
\label{sec:pic-preliminary}

\textbf{Agent memory pipeline.}
We abstract the retrieval-based memory workflow considered here into
construction, query-dependent reading, and answer generation.
Given history $\mathcal H$, construction $G$ produces a persistent memory
store $\mathcal D$. For query $q$, $\operatorname{Read}$ retrieves and assembles
evidence $E_q$ under context budget $\beta$, and inference model $F_\theta$
generates answer $a$:
\begin{equation}
\mathcal D=G(\mathcal H),\quad
E_q=\operatorname{Read}(q,\mathcal D;\beta),\quad
a=F_\theta(q,E_q)
\label{eq:memory-pipeline}
\end{equation}
Here, $\theta$ denotes the target model's parameters.

\textbf{Position-independent KV reuse.}
Let $X=C_1\Vert\cdots\Vert C_m\Vert T$ contain reusable chunks $C_i$
and request-specific tokens $T$, where $\Vert$ denotes concatenation.
Position-independent caching (PIC) reuses chunk KV states under new prefixes
or orderings~\citep{hu2025epic,yao2025cacheblend,yang2025kvlink}.
At layer $\ell$, let $\widetilde{\mathrm{KV}}_\theta^{(\ell)}$ denote
cached pairs assembled in prompt order and aligned to current positions.
RoPE alignment adjusts key rotations while preserving values
(Appendix~\ref{app:rope-correction}); it does not recover interactions
with new preceding context, so direct reuse generally differs from full prefill.

Selective recomputation updates only part of this cache. Let $\mathcal U$
contain uncached or mandatory positions and $\mathcal R$ the cached positions
eligible for recomputation. A policy controlled by $\rho\in[0,1]$ selects
$I\subseteq\mathcal R$, and the target processes
$\mathcal S=\mathcal U\cup I$. Section~\ref{sec:method-recompute} defines the
selector-token budget and its mapping to $I$. Under the fixed-set execution,
the cache at each layer is formed as follows:
\begin{equation}
 \widehat{\mathrm{KV}}_\theta^{(\ell)}[i]
 =\begin{cases}
   \mathrm{KV}_{\theta,\mathrm{new}}^{(\ell)}[i] & i\in\mathcal S\\
   \widetilde{\mathrm{KV}}_\theta^{(\ell)}[i] & i\notin\mathcal S
  \end{cases}
 \label{eq:pic-cache-update}
\end{equation}
New pairs derive from current target states, initialized from first-layer
embeddings. For one head (index omitted), the updated pairs
$(\widehat K_\theta^{(\ell)},\widehat V_\theta^{(\ell)})$ yield the following
active-position output:
\begin{equation}
 O_\theta^{(\ell)}[\mathcal S]
 =\operatorname{softmax}_{\mathrm{row}}\!\left(
 \frac{Q_\theta^{(\ell)}[\mathcal S]
       (\widehat K_\theta^{(\ell)})^\top}{\sqrt{d_\theta}}
 +M_{\mathcal S}\right)\widehat V_\theta^{(\ell)}
 \label{eq:pic-active-attention}
\end{equation}
Here, $d_\theta$ is the head dimension and $M_{\mathcal S}$ enforces causality
using prompt positions. Active queries read all visible KV rows, including
unrecomputed ones; only their hidden states advance through the target layers.
The final prompt position belongs to $\mathcal U$ for autoregressive decoding.

\section{Motivation}
\label{sec:motivation}

\begin{figure}[t]
  \captionsetup{skip=1pt}
  \centering
  \includegraphics[width=0.75\linewidth]{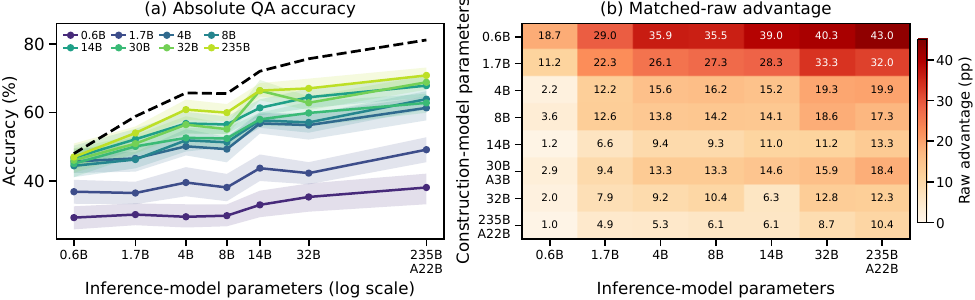}
  \caption{\textbf{Summary-based QA trails matched raw context across model scales.}
  LoCoMo QA with Qwen3 models and matched source sessions.
  (a) Absolute accuracy; colored curves use different construction models and
  the dashed line is the raw-context ceiling. (b) Raw-context advantage over
  summaries (pp). Shading shows 95\% paired cluster-bootstrap intervals.}
  \label{fig:motivation-summary-loss}
\end{figure}
Agent memory is constructed before queries are known, creating an asymmetry between construction and inference. Construction must decide what information to preserve without knowing which details will matter, whereas inference can access history with a specific query in hand. A single constructed representation is difficult to make both compact and sufficient for every query, while processing and retaining the full interaction history as reusable model state is unnecessarily expensive. This raises a basic question: what should be organized into memory in advance, and what should remain in the original history for query-specific access? The answer also determines what content must persist as reusable model state on the server. We first examine the role of constructed memory relative to raw history, and then study how this representation should interact with KV reuse.

\subsection{Constructed Memory as Compact Context}
\label{sec:motivation-roles}

\textbf{Observation 1: Query-blind summaries can omit evidence needed by future queries.}
Figure~\ref{fig:motivation-summary-loss} cross-evaluates construction and answering models across scales. For each question, we compare QA accuracy using the source sessions describing the relevant event with that using summaries constructed from the same sessions, thereby isolating the effect of memory representation from retrieval quality. Summary-based accuracy generally improves as either model scales up (Figure~\ref{fig:motivation-summary-loss}(a)). Yet, for the same answering model, matched raw context typically remains more accurate, and this advantage sometimes widens with stronger answering models (Figure~\ref{fig:motivation-summary-loss}(b)). This persistent gap is consistent with useful details being omitted during construction: stronger answering models can better exploit the original evidence, but cannot recover content absent from the summary. Scaling construction or answering alone does not eliminate the need for access to original evidence.

\begin{figure}[!htbp]
  \centering
  \captionsetup{justification=justified,singlelinecheck=false,skip=1pt}
  \begin{minipage}[t]{0.40\linewidth}
    \vspace{0pt}
    \centering
    \includegraphics[width=0.92\linewidth]{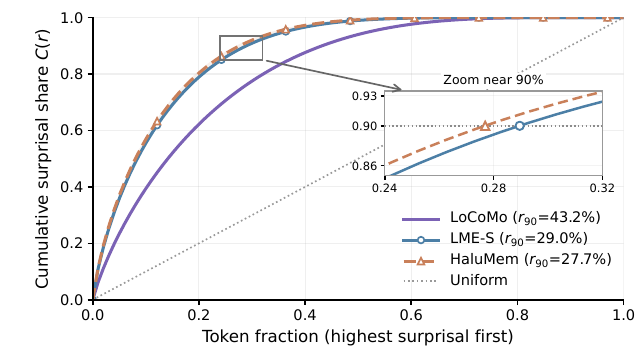}
    \captionof{figure}{\textbf{Surprisal concentrates in a fraction of history.}
    Qwen3-8B estimates averaged across histories; shading spans the
    interquartile range. $r_{90}$ gives the token fraction carrying
    90\% of surprisal on the mean curve.}
    \label{fig:history-surprisal}
  \end{minipage}%
  \hfill
  \begin{minipage}[t]{0.57\linewidth}
    \vspace{0pt}%
    \centering
    \includegraphics[width=0.92\linewidth]{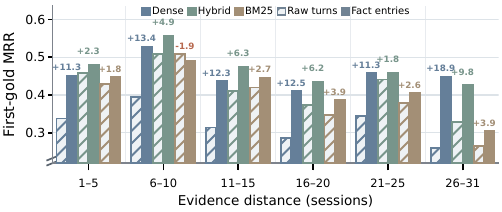}
    \captionof{figure}{\textbf{Constructed entries show higher MRR in most groups.}
    First-gold MRR on LoCoMo by evidence distance (sessions back to
    the earliest gold evidence).
    Labels give fact-entry minus raw-turn MRR.}
    \label{fig:motivation-retriever-gap}
    \label{tab:motivation-granularity}
  \end{minipage}
\end{figure}

\textbf{Observation 2: Constructed memory can help localize relevant history by organizing information.}
In a long interaction history, the agent must first locate the relevant source sessions. Observation 1 controls for retrieval by providing the relevant source context; in practice, however, those sources must first be located within a long interaction history.
Following the token-level self-information measure of \citet{li2023compressing}, Figure~\ref{fig:history-surprisal} shows that information is concentrated in only a fraction of history tokens, leaving substantial background content over which retrieval must search.
The matched-source setting in Observation 1 therefore isolates representation quality but understates the retrieval burden faced in practice.
We further compare source localization using raw turns and constructed fact entries.
Figure~\ref{fig:motivation-retriever-gap} groups questions by evidence distance under BM25, dense, and hybrid retrieval.
Constructed fact entries achieve higher first-gold mean reciprocal rank (MRR; Appendix~\ref{app:exploration}) in most groups, including evidence farther back in the history.
Importantly, helping locate relevant sources is distinct from independently preserving every detail needed for answering.
Constructed memory and original history are therefore complementary: the former organizes dispersed information and helps localize relevant sources, while the latter preserves the original evidence needed for query-specific access.

\begin{tcolorbox}[memoryobservation,title={Insight 1.}]
\textbf{Construct memory for compact context while preserving access to original evidence.}
Constructed memory provides organized context for retrieval and answering,
while the original history remains available for query-specific evidence
access. This division allows the constructed representation to remain
compact without making it the sole source of evidence.
\end{tcolorbox}
\begin{figure}[t]
  \captionsetup{justification=justified,singlelinecheck=false,skip=1pt}
  \centering
  \begin{minipage}[t]{0.43\linewidth}
    \vspace{0pt}
    \centering
    \includegraphics[width=\linewidth]{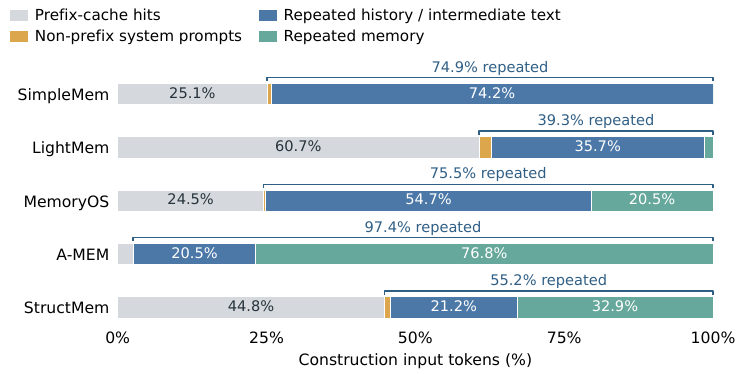}
    \captionof{figure}{\textbf{Repeated inputs beyond shared prefixes.}
    LoCoMo construction. Brackets: non-prefix repeats; gray: prefix-cache hits.}
    \label{fig:cost-decomposition}
  \end{minipage}\hfill
  \begin{minipage}[t]{0.55\linewidth}
    \vspace{0pt}%
    \centering
    \includegraphics[width=\linewidth]{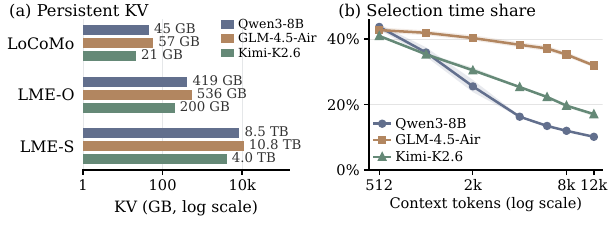}
    \captionof{figure}{\textbf{Storage and selection constrain KV reuse.}
    (a) Full-history BF16 KV estimates (compressed MLA for Kimi-K2.6).
    (b) FusionRAG selection's share of TTFT.}
    \label{fig:pic-memory-constraints}
    \label{fig:query-selection-overhead}
  \end{minipage}
\end{figure}

\subsection{Opportunities and Constraints of KV Reuse}
\label{sec:motivation-reuse}
Agent-memory workloads expose reuse opportunities across construction and inference, but incur different costs.
During construction, recurring instructions, history, intermediate outputs, and memory entries are repeatedly encoded across calls, creating repeated prefill.
During inference, memory is repeatedly accessed by queries, so reusing its computation requires KV states to persist across requests, introducing long-term storage cost.
Position-independent KV reuse also incurs execution overhead: it must determine which cached positions require correction and then partially recompute states under the new context.
We examine these reuse opportunities and PIC execution costs in turn.

\textbf{Observation 3: Memory workloads expose distinct reuse opportunities across construction and inference.}
Figure~\ref{fig:cost-decomposition} profiles construction inputs across five representative memory systems.
Beyond conventional prefix-cache hits, 39.3--97.4\% of processed input tokens recur as instructions, history, intermediate outputs, or memory entries.
Because these segments often appear under different prefixes, conventional prefix caching cannot reuse them.
This motivates position-independent KV reuse across construction calls. Inference-time reuse introduces a different constraint: reusable KV states must persist across queries.
Figure~\ref{fig:pic-memory-constraints}(a) shows that retaining complete histories as KV states incurs substantial storage that grows with history length.
The original history can instead remain accessible as text, while compact memory provides a smaller target for persistent KV reuse.

\textbf{Observation 4: Compact memory reduces KV storage but leaves substantial selection overhead.}
PIC execution lies on the critical path to the first token: query-guided reuse first selects cached positions for correction and then partially re-prefills those positions with the target model.
Figure~\ref{fig:pic-memory-constraints}(b) shows that selection accounts for a substantial fraction of TTFT, and this fraction increases as the reused context becomes shorter.
As partial re-prefill shrinks with shorter reusable context, selection becomes an increasingly prominent part of the remaining execution.

Together, these observations reveal a coupled design problem.
Compacting the reusable representation reduces persistent KV storage, but cannot eliminate the selection overhead of PIC; conversely, PIC can reduce repeated computation for a given context, but does not decide what historical content should become long-lived model state.
Agent memory provides this upstream design choice, allowing compact memory to remain resident as reusable KV while original history stays available as text for on-demand evidence access.

\begin{tcolorbox}[memoryobservation,title={Insight 2.}]
\textbf{Co-design memory representation with KV reuse.}
Memory representation determines what should be retained for reuse, while PIC determines how efficiently that state can be adapted to new contexts.
The two layers should therefore jointly reduce persistent state and online reuse overhead.
\end{tcolorbox}

\section{Method}
\label{sec:method}

\ours{} combines both insights: it constructs and reads compact memory, then adds evidence from linked sources.
It persistently caches memory states and processes raw content as needed.
Section~\ref{sec:method-overview} defines construction and reading in Equation~(\ref{eq:memory-pipeline}); Section~\ref{sec:method-recompute} defines low-cost selection of recomputation positions in Equation~(\ref{eq:pic-cache-update}).

\subsection{Compact Memory with Complementary Retrieval}
\label{sec:method-overview}

Compression can omit details needed by future queries, while reading entire
original records introduces irrelevant background. Following Insight~1,
\ours{} combines two evidence views: compact memory summaries supply organized
context, and retrieval within their associated source regions supplies original details.
To instantiate Equation~\ref{eq:memory-pipeline}, construction $G$ retains
$\mathcal D=(\mathcal M,\mathcal H)$, where $\mathcal M$ contains compact summaries.
We implement $\operatorname{Read}$ through retrieval and reranking $R$,
summary rendering $A_{\mathrm m}$, and query-guided raw-window assembly
$A_{\mathrm h}$. Let $S_q$ be the complete summaries selected from
$R(q,\mathcal M)$ with target budget $\beta_{\mathrm m}$, and let
$\operatorname{Src}(m)$ denote the original source units cited by summary $m$.
Their union defines the source region
$\mathcal H_q=\bigcup_{m\in S_q}\operatorname{Src}(m)\subseteq\mathcal H$
for complementary retrieval. With $\beta=(\beta_{\mathrm m},\beta_{\mathrm h})$,
the read operation assembles evidence as follows:
\begin{equation}
E_q=\operatorname{Read}(q,\mathcal D;\beta)
=A_{\mathrm m}(S_q)\Vert A_{\mathrm h}\!\left(q,R(q,\mathcal H_q);\beta_{\mathrm h}\right)
\label{eq:assembled-context}
\end{equation}
Here, $\beta_{\mathrm m}$ controls summary selection, and $\beta_{\mathrm h}$ controls raw-window assembly.

\textbf{Construction $G$: one-pass consolidation.}
We split sessions into chronological segments and use one construction-model
generation per segment to produce retrievable items. The model is instructed to
consolidate repeated or complementary descriptions, keep requests with answers,
and record changes with temporal context. This reduces repeated background while
keeping related information together. Each item records its source identifiers
for subsequent source retrieval. Items are appended without retrieving or rewriting existing memory,
avoiding repeated maintenance.

\textbf{Retrieval $R$: summaries followed by source details.}
We first apply hybrid retrieval and reranking to $\mathcal M$ and select
complete summaries into $S_q$. Their source identifiers locate and deduplicate
the original units forming $\mathcal H_q$. We then apply hybrid retrieval and
reranking with the same query $q$ within $\mathcal H_q$ to select raw candidates.
The summaries provide organized context and locate relevant history regions;
retrieval within those regions supplies details that the summaries may omit.

\textbf{Evidence assembly: complete items and local windows.}
Summary selection retains complete items in relevance order, using
$\beta_{\mathrm m}$ as its target budget, and $A_{\mathrm m}$ renders the
selected set $S_q$. Keeping an item intact preserves
conditions and update relationships that sentence-level trimming could separate.
Raw evidence, however, may occupy only a small part of a source.
$A_{\mathrm h}$ scores spans against $q$, ranks sources by their best span,
and first admits
fitting seed spans across sources. It then uses the remaining
$\beta_{\mathrm h}$ to expand each window with its best-scoring feasible
adjacent spans. This gives multiple
sources a chance to enter the context before expanding individual windows.
Budget checks count fully rendered inference-model tokens, including source
headers, and selected windows are copied verbatim. The complete procedure
appears in Appendix~\ref{app:agent-memory-config}.

We order each evidence view chronologically to form $E_q$.
The inference model then generates $a=F_\theta(q,E_q)$ in one call,
completing the workflow in Equation~\ref{eq:memory-pipeline}.
Each answer combines compact summaries with a small amount of raw evidence
retrieved for that query. We therefore retain only summary KV states for PIC
reuse across queries. The original history remains as text, and selected few
raw evidence receive full prefill without persistent KV caching. This
reduces persistent KV storage while preserving access to original details for answering.

\subsection{KV Reuse with a Lightweight Selector}
\label{sec:method-kv}
\label{sec:method-recompute}

Reusing a summary in a new prompt can change its preceding context, so its
cached KV states may need correction. Query-guided PIC selects tokens for
recomputation based on task relevance~\citep{wang2026fusionrag,prophetkv},
but this selection adds online overhead~\citep{yan2026qcfuse}.
We introduce a lightweight selector to reduce this overhead. A small model
$F_\phi$ selects token positions $I$, and the target model $F_\theta$
recomputes their KV states following Equation~\ref{eq:pic-cache-update}.

When $F_\theta$ builds the KV cache for each document chunk $C_i$, $F_\phi$
also prefills the same chunk once and caches only its keys from later layers
$\mathcal L$. Online, $F_\phi$ encodes the short task text $\tau$ independently
of cached context. For inference, $\tau$ is the user question; for construction,
we phrase the task objective as a single-sentence question.
We align task queries and cached keys with the task after the chunks.
At layer $\ell$ and head $h$, let
$Q_{\phi,h}^{(\ell)}\in\mathbb R^{m_{\mathrm d}\times d_\phi}$ and
$K_{\phi,h}^{(\ell)}\in\mathbb R^{n_{\mathrm d}\times d_\phi}$ denote task
queries and cached keys. The average task-attention score of cached token $j$
is computed as follows:
\begin{equation}
s_\phi(j)
 =\frac{1}{|\mathcal L|H_\phi m_{\mathrm d}}
   \sum_{\ell\in\mathcal L}\sum_{h=1}^{H_\phi}
   \sum_{u=1}^{m_{\mathrm d}}
   \left[\operatorname{softmax}_{\mathrm{row}}\!\left(
   \frac{Q_{\phi,h}^{(\ell)}(K_{\phi,h}^{(\ell)})^\top}{\sqrt{d_\phi}}
   \right)\right]_{u,j}
\label{eq:draft-query-scoring}
\end{equation}
Here $m_{\mathrm d},n_{\mathrm d}$ count task and cached selector tokens,
$H_\phi$ counts query heads, and $d_\phi$ is their query--key dimension. Each
row normalizes over all cached keys before eligibility filtering. Let
$\mathcal R_{\mathrm d}$ be the selector-token positions whose source spans
overlap eligible target positions in $\mathcal R$. We set
$k=\lfloor\rho|\mathcal R_{\mathrm d}|\rfloor$ and take the top-$k$ scores to
obtain $I_{\mathrm d}\subseteq\mathcal R_{\mathrm d}$. We map their source spans
to overlapping eligible target tokens to obtain $I\subseteq\mathcal R$
(Appendix~\ref{app:cross-tokenizer-mapping}). Mandatory positions $\mathcal U$
do not count toward this budget; tokenizer boundaries can change the realized
ratio $|I|/|\mathcal R|$. At each layer, the target updates
$\mathcal S=\mathcal U\cup I$ and reuses the remaining KV rows. 

\begin{wraptable}{r}{0.46\linewidth}
\centering
\vspace{-6pt}
\begingroup
\renewcommand{\scriptsize}{\fontsize{8}{9}\selectfont}
\captionsetup{font=scriptsize,skip=3pt,justification=raggedright,singlelinecheck=false}
\caption{Savings from replacing target-model selection with lightweight
selection at 1K context.}
\label{tab:selection-cost}
\fontsize{8}{9}\selectfont
\setlength{\tabcolsep}{1pt}
\renewcommand{\arraystretch}{1.05}
\begin{tabular*}{\linewidth}{@{\extracolsep{\fill}}lccc@{}}
\toprule[0.4pt]
Target model & TFLOPs$\downarrow$ & Selection time$\downarrow$ & Extra KV$\uparrow$ \\
\midrule[0.25pt]
Qwen3-8B & 94.7\% & 85.3\% & +2.08\% \\
GLM-4.5-Air & 97.0\% & 99.3\% & +1.63\% \\
Kimi-K2.6 & 98.8\% & 92.5\% & +4.37\% \\
\bottomrule[0.4pt]
\end{tabular*}
\endgroup
\vspace{-6pt}
\end{wraptable}

Persistent keys amortize context encoding across requests, leaving a short
task prefill, scoring, and token selection online. Table~\ref{tab:selection-cost}
quantifies these savings at 1K context: lightweight selection reduces
selection time by 85.3--99.3\% across three targets, with 1.6--4.37\% estimated
extra KV storage. Appendix~\ref{app:tokenizer-alignment} details the KV reuse procedure.

\raggedbottom
\section{Experiments}
\label{sec:experiments}

\subsection{Experimental Setup}
\textbf{Datasets and models.}
We evaluate on LoCoMo~\citep{maharana2024locomo} (1,540 questions),
LongMemEval-S (LME-S)~\citep{wu2025longmemeval} (500 questions), and
HaluMem-Medium~\citep{zhang2025halumem} (3,467 questions), using
Qwen3-8B~\citep{qwen3technicalreport2025},
GLM-4.5-Air~\citep{glm45team2025}, and Kimi-K2.6~\citep{kimi2025k2}.

\textbf{Baselines and metrics.}
We compare with LightMem~\citep{fang2026lightmem}, A-MEM~\citep{xu2025amem},
MemoryOS~\citep{kang2025memoryos}, SimpleMem~\citep{liu2026simplemem},
StructMem~\citep{xu2026structmem}, and raw-history RAG.
We report token F1 and semantic accuracy judged by GLM-5.3, both on a
0--100 scale.
Efficiency metrics cover token usage, executed prefill, latency, and KV storage.
Token costs sum input and output unless reported separately.
Appendix~\ref{app:implementation} provides details on more configurations.

\subsection{Overall Performance}
\label{sec:exp-overall}

\begin{table}[!ht]
\centering
\captionsetup{font=small,skip=4pt}
\caption{Answer quality and mean per-sample token costs.
In counts executed prefill tokens (including recomputation, excluding cache hits);
Out counts generated tokens. Constr./Infer.: memory construction/retrieval and
answering; k/M: $10^3$/$10^6$ tokens; --: unavailable.
Bold/underline mark best/second-best quality scores. \ours{} uses no KV reuse;
$\dagger$ reuses memory KV, and $\ddagger$ also reuses KV during construction.}
\renewcommand{\arraystretch}{0.92}
\setlength{\tabcolsep}{0.9pt}
\scriptsize
\newcolumntype{A}{>{\centering\arraybackslash}p{16pt}}
\newcolumntype{B}{>{\centering\arraybackslash}p{19pt}}
\begin{tabular}{@{}cAABBBB@{\hspace{2pt}}AABBBB@{\hspace{2pt}}AABBBB@{}}
\toprule
\multirow{3}{*}{\textbf{Method}} &
\multicolumn{6}{c}{\textbf{LoCoMo}} &
\multicolumn{6}{c}{\textbf{LME-S}} &
\multicolumn{6}{c}{\textbf{HaluMem}} \\
\cmidrule(lr){2-7}\cmidrule(lr){8-13}\cmidrule(lr){14-19}
 & \multirow{2}{*}{\textbf{F1}} & \multirow{2}{*}{\textbf{ACC}} &
\multicolumn{2}{c}{\textbf{Constr.}} & \multicolumn{2}{c}{\textbf{Infer.}} &
\multirow{2}{*}{\textbf{F1}} & \multirow{2}{*}{\textbf{ACC}} &
\multicolumn{2}{c}{\textbf{Constr.}} & \multicolumn{2}{c}{\textbf{Infer.}} &
\multirow{2}{*}{\textbf{F1}} & \multirow{2}{*}{\textbf{ACC}} &
\multicolumn{2}{c}{\textbf{Constr.}} & \multicolumn{2}{c}{\textbf{Infer.}} \\
\cmidrule(lr){4-5}\cmidrule(lr){6-7}\cmidrule(lr){10-11}\cmidrule(lr){12-13}\cmidrule(lr){16-17}\cmidrule(lr){18-19}
 &  &  & \textbf{In} & \textbf{Out} & \textbf{In} & \textbf{Out} &  &  &
\textbf{In} & \textbf{Out} & \textbf{In} & \textbf{Out} &  &  &
\textbf{In} & \textbf{Out} & \textbf{In} & \textbf{Out} \\
\midrule

\rowcolor{qwenbar}\multicolumn{19}{c}{\qwenlogo\ \textbf{Qwen3-8B}}\\
\midrule
\rowcolor{qwenlav} Raw RAG & 32.64 & 49.14 & -- & -- & 3.6k & 22 & 26.47 & 51.00 & -- & -- & 8.6k & 30 & 23.87 & 65.56 & -- & -- & 3.6k & 27 \\
\rowcolor{qwenlav} SimpleMem & 42.78 & 50.78 & 41.9k & 71.8k & 16.2k & 736 & 25.43 & 30.40 & 138.1k & 65.0k & 17.3k & 773 & 23.87 & 53.85 & 420.9k & 545k & 5.0k & 1.9k \\
\rowcolor{qwenlav} LightMem & 39.27 & 44.61 & 33.8k & 46.7k & 3.0k & 14 & 25.89 & 51.00 & 76k & 19k & 1.1k & 13 & 19.89 & 71.30 & 894.1k & 159k & 4.4k & 19 \\
\rowcolor{qwenlav} MemoryOS & 37.69 & 42.87 & 200.8k & 107k & 5.9k & 21 & 30.56 & 47.60 & 513.3k & 61.3k & 8.5k & 17 & 15.21 & 72.72 & 817.2k & 298k & 6.6k & 248 \\
\rowcolor{qwenlav} A-MEM & 34.77 & 41.23 & 1.22M & 104k & 4.4k & 12 & 33.36 & 42.60 & 2.75M & 186k & 8.5k & 13 & 14.20 & 44.45 & 3.22M & 1.49M & 2.5k & 78 \\
\rowcolor{qwenlav} StructMem & 41.41 & 45.39 & 217.9k & 66.5k & 3.0k & 20 & 26.92 & 49.80 & 343k & 74.8k & 1.2k & 12 & 19.92 & 68.68 & 5.64M & 128k & 4.6k & 17 \\
\addlinespace[0.9ex]
\hdashline
\addlinespace[0.6ex]
\rowcolor{qwenlav} \ours{} & \textbf{47.46} & \textbf{62.92} & 53.2k & 11.5k & 1.1k & 10 & \textbf{44.41} & \textbf{61.40} & 136.3k & 18.8k & 1.6k &56 & \underline{38.75} & \textbf{74.94} & 349k & 64.5k & 1.1k & 61 \\
\rowcolor{qwenlav} \ours{}$^{\dagger}$ & \underline{45.88} & \underline{60.39} & 53.2k & 11.5k & 457 & 13 & 40.97 & \underline{60.40} & 136.3k & 18.8k & 749 & 61 & \textbf{40.29} & 73.59 & 349k & 64.4k & 510 & 50 \\
\rowcolor{qwenlav} \ours{}$^{\ddagger}$ & 43.79 & 54.28 & 17.8k & 7.4k & 459 & 13 & \underline{41.90} & 59.60 & 42.8k & 15.0k & 749 & 61 & 36.90 & \underline{73.69} & 107k & 50.5k & 470 & 64 \\

\addlinespace[0.4ex]
\midrule

\rowcolor{glmbar}\multicolumn{19}{c}{\zhipulogo\ \textbf{GLM-4.5-Air}}\\
\midrule
\rowcolor{glmblue} SimpleMem & \textbf{52.20} & 65.78 & 41.1k & 85.3k & 12.7k & 736 & 43.25 & 66.40 & 169.3k & 130k & 13.3k & 829 & 33.54 & 69.02 & 298.7k & 590k & 2.0k & 968 \\
\rowcolor{glmblue} LightMem & 41.99 & 45.00 & 33.7k & 48.9k & 2.1k & 4 & 36.26 & 59.60 & 70.3k & 20.3k & 722 & 7 & 19.76 & 69.77 & 916.3k & 209k & 2.9k & 9 \\
\rowcolor{glmblue} MemoryOS & 39.72 & 44.64 & 183.2k & 96.6k & 4.8k & 7 & 30.08 & 57.80 & 481.9k & 55.8k & 8.1k & 20 & 16.10 & 73.70 & 842.2k & 341k & 6.4k & 277 \\
\rowcolor{glmblue} A-MEM & 38.67 & 42.86 & 2.66M & 558k & 9.3k & 11 & 38.20 & 41.00 & 2.97M & 265k & 8.6k & 13 & 21.55 & 47.59 & 3.88M & 1.56M & 3.8k & 81 \\
\rowcolor{glmblue} StructMem & 44.31 & 49.81 & 207.3k & 75.9k & 5.0k & 5 & 38.34 & 66.60 & 321.3k & 90.7k & 839 & 7 & 19.87 & 61.43 & 1.53M & 233k & 3.1k & 9 \\
\addlinespace[0.9ex]
\hdashline
\addlinespace[0.6ex]
\rowcolor{glmblue} \ours{} & \underline{51.67} & \textbf{71.82} & 47.1k & 14.4k & 1.0k & 10 & \textbf{48.45} & \textbf{75.20} & 127.3k & 26.2k & 1.6k & 64 & \textbf{39.33} & \underline{80.58} & 306.9k & 51k & 1.1k & 71 \\
\rowcolor{glmblue} \ours{}$^{\dagger}$ & 50.15 & \underline{66.56} & 47.1k & 14.4k & 477 & 10 & 47.03 & \underline{74.60} & 127.3k & 26.2k & 763 & 67 & \underline{39.03} & \textbf{81.77} & 306.9k & 51k & 515 & 74 \\
\rowcolor{glmblue} \ours{}$^{\ddagger}$ & 48.78 & 63.12 & 15.3k & 9.8k & 464 & 8 & \underline{47.24} & 73.60 & 39.4k & 19.6k & 729 & 65 & 38.06 & 80.53 & 93.3k & 60.6k & 516 & 75 \\

\addlinespace[0.4ex]
\midrule

\rowcolor{kimibar}\multicolumn{19}{c}{\kimilogo\ \textbf{Kimi-K2.6}}\\
\midrule
\rowcolor{kimipeach} SimpleMem & \textbf{53.56} & 73.77 & 38.2k & 81.5k & 13.0k & 972 & 49.78 & 74.40 & 189.6k & 248k & 15.3k & 1.1k & 28.15 & 60.54 & 302.9k & 1.23M & 11.1k & 10.7k \\
\rowcolor{kimipeach} LightMem & 50.18 & 61.36 & 37.9k & 42.2k & 2.2k & 20 & 44.36 & 68.80 & 70.4k & 19.2k & 700 & 7 & 14.67 & 71.65 & 951.6k & 351k & 5.4k & 35 \\
\rowcolor{kimipeach} MemoryOS & 48.11 & 58.36 & 210.3k & 131k & 7.2k & 11 & 37.80 & 67.80 & 532.5k & 78.8k & 8.2k & 36 & 16.32 & 78.74 & 1.89M & 713k & 6.6k & 354 \\
\rowcolor{kimipeach} A-MEM & 42.27 & 54.03 & 3.64M & 665k & 16.7k & 12 & 45.89 & 59.40 & 3.31M & 357k & 12.2k & 10 & 25.62 & 57.95 & 2.73M & 1.64M & 3.6k & 29 \\
\rowcolor{kimipeach} StructMem & \underline{53.31} & 67.40 & 197.8k & 67.5k & 6.4k & 23 & 46.45 & 74.00 & 281.7k & 55.7k & 821 & 7 & 14.45 & 58.37 & 1.48M & 386k & 5.4k & 35 \\
\addlinespace[0.9ex]
\hdashline
\addlinespace[0.6ex]
\rowcolor{kimipeach} \ours{} & 51.62 & \textbf{76.23} & 46k & 11.2k & 1.1k & 14 & \textbf{50.49} & \underline{83.20} & 126.3k & 35.5k & 1.7k & 88 & \textbf{38.80} & \textbf{81.88} & 299.8k & 35.3k & 1.1k & 95 \\
\rowcolor{kimipeach} \ours{}$^{\dagger}$ & 46.68 & \underline{74.48} & 46k & 11.2k & 496 & 15 & \underline{50.15} & \textbf{84.60} & 126.3k & 35.5k & 817 & 98 & \underline{36.61} & 80.64 & 299.8k & 35.3k & 514 & 109 \\
\rowcolor{kimipeach} \ours{}$^{\ddagger}$ & 46.09 & 73.31 & 15k & 8.7k & 493 & 16 & 48.37 & 81.20 & 39.1k & 30.3k & 815 & 99 & 35.66 & \underline{80.73} & 91.2k & 58.0k & 516 & 112 \\

\bottomrule
\end{tabular}
\par\smallskip
\label{tab:main-multibackbone}
\end{table}

\noindent\textbf{RQ1: Does FlashMem improve the end-to-end quality–cost trade-off?}
Table~\ref{tab:main-multibackbone} shows consistent accuracy gains across
datasets and model families. On Qwen3-8B, \ours{} achieves relative gains of
\textbf{10.94\%/33.12\%/62.34\%} in F1 and
\textbf{23.91\%/20.39\%/3.05\%} in accuracy over the strongest
baseline for each metric on LoCoMo/LME-S/HaluMem, respectively,
while lowering token usage relative to SimpleMem by up to \textbf{57.2\%} during
construction and \textbf{93.4\%} during inference.
The same accuracy advantage holds on every dataset with the larger
GLM-4.5-Air and Kimi-K2.6 backbones.
\par

Quality also remains competitive as KV reuse expands from
inference alone (\ours{}$^{\dagger}$) to both construction and inference
(\ours{}$^{\ddagger}$): Both variants achieve competitive answer quality across datasets and model
backbones. Even with reuse in
both phases, \ours{}$^{\ddagger}$ achieves 59.6\% accuracy on LME-S,
compared with 51.0\% for the strongest baseline on Qwen3-8B.

\noindent\textbf{RQ2: Do source links help recover evidence for answering?}
Each model writes its own summaries but receives only raw dialogue when answering.
We compare global RAG with retrieval from the regions linked to selected summaries.
Both methods use Qwen3-Embedding-0.6B and the same 150-token evidence cap.
GLM-5.3 judges the answers blind to the retrieval method.
For gold-turn recall, we use BGE-M3 and average the fraction of each question's annotated turns
recovered in the top $K$ distinct retrieved turns. Both experiments rerank 105 fragments per question
with BGE-Reranker-v2-M3.

\begin{table}[H]
  \centering
  \captionsetup{position=top,font=footnotesize,labelfont=bf,skip=3pt,justification=centering}
  \definecolor{qagain}{RGB}{196,216,196}
  \definecolor{recallgain}{RGB}{232,208,174}
  \newcommand{\gainlegend}[3]{%
    {\fontsize{7.5}{8.5}\selectfont Relative gain\enspace #1\,%
     \tikz[baseline=-0.25ex]{\shade[left color=#3!8,right color=#3] (0,0) rectangle (0.75,0.12);}%
     \,#2}}
  \setlength{\tabcolsep}{1.7pt}
  \setlength{\heavyrulewidth}{0.55pt}
  \setlength{\lightrulewidth}{0.3pt}
  \renewcommand{\arraystretch}{1.08}
  \fontsize{8.5}{10}\selectfont
  \begin{minipage}[t]{0.55\linewidth}
    \centering
    \captionsetup{type=table}
    \caption[LoCoMo raw-evidence accuracy]{LoCoMo accuracy (\%) on raw dialogue for Llama, Qwen3-8B, Gemma-4, GLM-4.5-Air, DeepSeek and Kimi.}
    \label{tab:source-link-qa}
    \begin{tabular*}{\linewidth}{@{\extracolsep{\fill}}l*{6}{c}@{}}
      \toprule
      & Llama & Qwen3 & Gemma & GLM & DeepSeek & Kimi \\
      \midrule
      RAG    & 29.16 & 37.92 & 42.86 & 43.70 & 44.16 & 49.48 \\
      Linked & \cellcolor{qagain!80}37.27 & \cellcolor{qagain!100}49.29
             & \cellcolor{qagain!69}54.29 & \cellcolor{qagain!32}53.57
             & \cellcolor{qagain!84}56.62 & \cellcolor{qagain!34}60.78 \\
      \bottomrule
    \end{tabular*}\par
    \gainlegend{20\%}{30\%}{qagain}
  \end{minipage}\hfill
  \begin{minipage}[t]{0.423\linewidth}
    \centering
    \captionsetup{type=table}
    \caption[LoCoMo gold-turn recall]{LoCoMo gold-turn recall (\%) with Qwen3-8B summaries and BGE-M3 retrieval.}
    \label{tab:source-link-recall}
    \begin{tabular*}{\linewidth}{@{\extracolsep{\fill}}l*{6}{c}@{}}
      \toprule
      $K$    & 1 & 3 & 5 & 10 & 20 & 50 \\
      \midrule
      RAG    & 51.57 & 66.57 & 70.61 & 74.14 & 75.77 & 76.18 \\
      Linked & \cellcolor{recallgain!28}53.29 & \cellcolor{recallgain!57}71.92
             & \cellcolor{recallgain!63}76.93 & \cellcolor{recallgain!70}81.68
             & \cellcolor{recallgain!86}85.36 & \cellcolor{recallgain!93}86.78 \\
      \bottomrule
    \end{tabular*}\par
    \gainlegend{0\%}{15\%}{recallgain}
  \end{minipage}
\end{table}

Using summaries only to locate raw evidence improves LoCoMo answer accuracy over global RAG
by 8.12--12.47 percentage points across the six models, including an 11.36-point gain for
Qwen3-8B (Table~\ref{tab:source-link-qa}).
With Qwen3-8B summaries guiding BGE-M3 retrieval, source links recover more annotated turns
at every depth tested, raising mean Recall@10 from 74.14\% to 81.68\%
(Table~\ref{tab:source-link-recall}).

\subsection{Efficiency Analysis}
\label{sec:exp-efficiency}
\label{sec:exp-reuse}
\begin{figure}[!htbp]
  \captionsetup{font=small,skip=2pt}
  \centering
  \includegraphics[width=\linewidth]{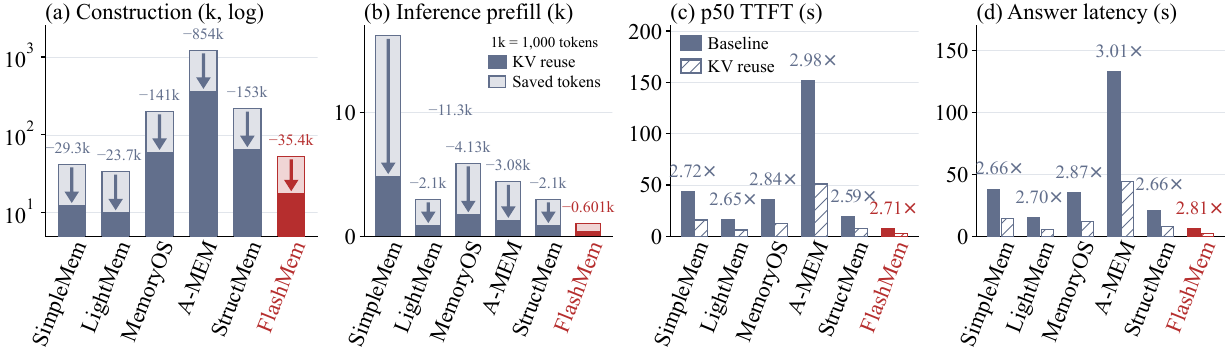}
  \caption{\textbf{Construction and inference with KV reuse on LoCoMo.}
  (a,b) Prefill savings: 30\% recomputation projections for baselines,
  measured counts for \ours{}. (c,d) Baseline/reuse latency; labels show speedups.}
  \label{fig:build-qa-efficiency}
\end{figure}

\noindent\textbf{RQ3: How does \ours{} reduce construction and inference overhead?}
Figure~\ref{fig:build-qa-efficiency} compares six memory methods on LoCoMo/Qwen3-8B.
SimpleMem/A-MEM/\ours{} save 29.3k/854k/35.4k construction prefill tokens
and 11.34k/3.08k/0.601k answering prefill tokens per query (panels~a,b).
Baselines use 30\% recomputation projections; \ours{} uses measured counts.
Median TTFT and mean answer-latency speedups are 2.72/2.98/2.71$\times$
and 2.66/3.01/2.81$\times$, respectively (panels~c,d).

Figure~\ref{fig:cost-breakeven} plots projected token-equivalent savings
relative to raw RAG, which has no memory construction cost.
$Q$ is the query count, and $Q^*$ marks the zero crossing where
query savings offset construction cost;
Appendix~\ref{app:cost-recomputation-projection} details the cost model.
On LoCoMo10, \ours{} breaks even after approximately 258 queries, versus 1,324
and 4,724 for LightMem and StructMem. Our framework lowers StructMem's construction
and inference costs, bringing its projected break-even point within
this workload.

\begin{figure}[!ht]
\captionsetup{font=small,justification=raggedright,singlelinecheck=false}
\noindent\makebox[\linewidth]{%
\begin{minipage}[t]{0.49\linewidth}
  \vspace{0pt}
  \centering
  \includegraphics[width=\linewidth]{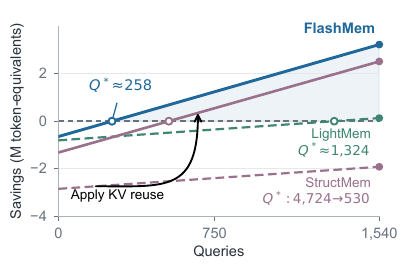}
  \caption{\textbf{Projected savings over repeated queries.}
  LoCoMo/Qwen3-8B versus raw RAG; $Q^*$ marks token-equivalent break-even.}
  \label{fig:cost-breakeven}
\end{minipage}\hfill%
\begin{minipage}[t]{0.49\linewidth}
  \vspace{0pt}
  \centering
  \includegraphics[width=\linewidth]{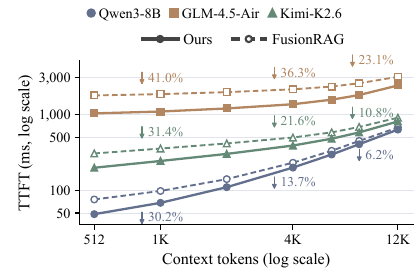}
  \caption{\textbf{TTFT across context lengths.}
  Paired means at 30\% recomputation; labels show reductions versus~FusionRAG.}
  \label{fig:selector-ttft-lengths}
\end{minipage}%
}
\end{figure}
\FloatBarrier

\noindent\begin{minipage}[t]{0.54\linewidth}
\vspace{0pt}
\noindent\textbf{RQ4: How does \ours{} reduce PIC execution and storage overhead?}
Figure~\ref{fig:selector-ttft-lengths} compares our method at 30\% recomputation. With 1K cached tokens, profiled TTFT
falls by 30.2\%/41.0\%/31.4\% on
Qwen3-8B/GLM-4.5-Air/Kimi-K2.6, respectively.
Relative gains grow at shorter contexts, where selection accounts
for more of PIC execution.
Figure~\ref{fig:compression} shows 86.9\%/89.6\%/93.7\% lower persistent
cache capacity than full-history caching on
LoCoMo/LME-S/HaluMem with Qwen3-8B. For \ours{}, the reported footprint
includes both target-model KV states and the selector model's cached keys.
The dashed raw-history references use the same target-model KV format.
This reflects our co-design:
summaries provide organized context, while complementary retrieval within
their associated source regions supplies query-specific details. This keeps
summaries compact for persistent KV reuse.
\end{minipage}\hfill%
\begin{minipage}[t]{0.43\linewidth}
\vspace{0pt}
\centering
\includegraphics[width=\linewidth]{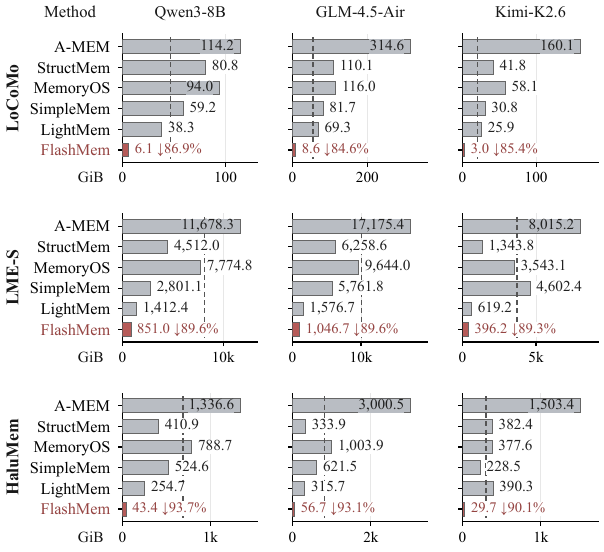}
\captionsetup{font=footnotesize,skip=3pt,justification=raggedright,singlelinecheck=false}
\captionof{figure}{\textbf{Persistent KV storage.}
BF16 target KV plus estimated selector keys for FlashMem. Dashed lines: raw history;
red: reductions from raw history.}
\label{fig:compression}
\end{minipage}\par

\section{Conclusion}
\label{sec:conclusion}

In this paper, we presented FlashMem, which co-designs compact memory with lightweight KV reuse. One-pass construction and source-linked retrieval preserve access to original evidence while reducing processing and persistent cache costs. Reuse across construction and inference reduces repeated prefill, while a small selector lowers the overhead of choosing recomputation positions.

\par\WFclear
\clearpage
\endgroup

\bibliography{iclr2027_conference}
\bibliographystyle{iclr2027_conference}

\clearpage
\appendix
\input{sections/appendix_contents}
\section{Experimental Setup and Implementation}
\label{app:implementation}

We describe component-study settings, benchmark protocols, and baseline
implementations. Main-table and diagnostic configurations are identified
separately where they differ.

\subsection{Models and Server-Side Setup}
\label{app:implementation-common}

\paragraph{Models.}
Qwen3-8B~\citep{qwen3technicalreport2025} is the default model for both inference and construction
for our component studies. It constructs summaries and answers questions
from the retrieved evidence.
The summary study in Figure~\ref{fig:motivation-summary-loss} varies
construction- and inference-model sizes. The main comparison table
evaluates three inference backbones---Qwen3-8B,
GLM-4.5-Air~\citep{glm45team2025}, and Kimi-K2.6~\citep{kimi2025k2}.
The selector model is Qwen2.5-0.5B. The semantic judging protocol and default
parameters appear in Appendices~\ref{app:evaluation}
and~\ref{app:hyperparameters}.

\paragraph{Server-side configuration.}
The available server-side hardware is listed in Table~\ref{tab:hyperparameters};
the host runs Ubuntu 22.04. Benchmark generation and semantic judging use
separate endpoints.

\FloatBarrier

\subsection{Datasets}
\label{app:datasets}

\paragraph{LoCoMo.}
LoCoMo~\citep{maharana2024locomo} evaluates memory over 10 multi-session
conversations. We use 1,540 non-adversarial questions covering single-hop,
multi-hop, temporal, and open-domain reasoning. Individual diagnostic
studies use subsets determined by the availability of valid evidence
annotations or judgments; their sample sizes and exclusions are specified
with their results. Token counts depend on the tokenizer and history
serialization and are reported separately for each measurement.

\paragraph{LongMemEval.}
LongMemEval~\citep{wu2025longmemeval} evaluates information extraction,
multi-session reasoning, temporal reasoning, knowledge updates, and
abstention. The main comparison uses LongMemEval-S (LME-S). Component
and supporting studies also use LongMemEval-O (LME-O), with the same
500 questions:
\emph{LongMemEval-O} retains the evidence sessions, whereas
\emph{LongMemEval-S} includes additional conversation history. Comparing
the two measures performance with and without that additional retrieval
and reading burden; it does not isolate memory representation quality.
The raw-history analysis in Appendix~\ref{app:exp-entropy} uses the S variant.

\paragraph{HaluMem.}
HaluMem~\citep{zhang2025halumem} evaluates hallucination resistance of memory
systems at the operation level: memory extraction, memory update, and memory
question answering. Each of 20 simulated users carries a persona-grounded
history of roughly 70 sessions ($\sim$160K tokens per user, 3,467 questions
in the Medium version we use), interleaving factual dialogues with distractor
content; questions span fact recall, dynamic updates, multi-hop inference, and
conflict resolution. For the main comparison (Table~\ref{tab:main-multibackbone}),
each question is anchored to the session in which it is asked, and systems may
retrieve only from that session's causal past, testing whether memory
construction preserves correct facts under interleaved distractors and updates.
The information-theoretic analysis (\S\ref{app:exp-entropy}) additionally
scores each user's full concatenated history as one unit.

\FloatBarrier

\subsection{Baselines}
\label{app:baselines}

The baselines differ in their stored memory units and retrieval procedures.
We retain those procedures in the reproduced configurations rather than
replacing every system's retriever with the retrieval stack of \ours{}.
The descriptions below distinguish benchmark evaluation from the earlier
localization study, whose system coverage is narrower.

\paragraph{Raw-turn RAG.}
Raw RAG retrieves directly from benchmark turns without memory construction.

\paragraph{LightMem.}
LightMem~\citep{fang2026lightmem} organizes memory through compression,
short-term summarization, and long-term consolidation. In the reproduced
configuration, turns are rewritten into self-contained
\emph{fact entries} that serve as both its first-layer memory and its
dense-retrieval inference-time pool; every entry records its source turn.

\paragraph{A-MEM.}
A-MEM~\citep{xu2025amem} constructs notes containing a contextual
description, keywords, and tags. Insertion links a note to related notes
and may update their attributes. Inference-time retrieval searches the note
contents and indexed attributes; our HaluMem harness uses MiniLM embeddings
and retrieves the top 10 notes.

\paragraph{MemoryOS.}
MemoryOS~\citep{kang2025memoryos} maintains short-term interactions,
mid-term session memory, and long-term user and assistant information.
Inference retrieves from these tiers into one inference prompt. The baseline
retains its own update and retrieval procedures, including its MiniLM
embedding configuration in the HaluMem reproduction.

\paragraph{StructMem.}
StructMem~\citep{xu2026structmem} organizes events and their relationships
in a hierarchy. The reproduced configuration builds first-layer
\emph{event items} and second-stage
\emph{session summaries}, each covering the items of one session; inference
retrieves both through independent dense retrievals into a single inference prompt.
The localization-study configuration retrieves 60 entries and five summaries.

\paragraph{SimpleMem.}
SimpleMem~\citep{liu2026simplemem} constructs \emph{atomic facts} with
resolved references and timestamps, merges related context, and plans
retrieval for each query. It is included in the benchmark comparisons;
our HaluMem harness wraps the released implementation to count
construction and inference model usage, using its configured
Qwen3-Embedding-0.6B embedding endpoint. The localization study evaluates
LightMem and StructMem memory pools only.

\FloatBarrier

\subsection{Evaluation Protocol}
\label{app:evaluation}

\paragraph{Metrics.}
We report normalized token-level F1 and semantic accuracy judged against
the reference answer. Logical token usage counts model input and output
separately for construction and inference; inference usage covers
model calls from evidence retrieval through answer generation. Construction prefill counts
fresh and recomputed target positions separately from logical input tokens.

\paragraph{Judge.}
Accuracy is judged by GLM-5.3 under a single-field JSON constraint, using
the decoding settings in Table~\ref{tab:hyperparameters}. The judge is method-blind: it sees only the
question, reference, and candidate answer. The evaluation uses the prompt
below. Historical component studies identify their paired judgment
batches and sampling units alongside their results; absolute scores from
separate runs are not treated as interchangeable. The system prompt:

\begin{promptbox}
\begin{flushleft}
You are a strict, method-blind evaluator of question answering. Judge only whether the candidate answer is semantically correct according to the question and reference answer. Do not infer which system produced it.
\end{flushleft}
\end{promptbox}

\noindent The user template instantiates the question, reference, and
candidate under the following rules:

\begin{promptbox}
\begin{flushleft}
Decide whether the candidate answer is correct.

Rules:
1. Accept concise paraphrases, equivalent names, equivalent date/number formats, and a correct answer embedded in harmless extra explanation.
2. Reject a wrong person, entity, event, date, ordering, count, amount, or polarity; a contradiction; a refusal when the reference answers the question; or an answer missing a required list item, comparison, calculation, or event.
3. Extra text is harmless only if it does not add a materially false answer claim.
4. For open-ended preference or recommendation questions, the answer need not copy every example in the reference, but it must correctly use the core personal information required by the reference.
5. Treat the reference as the scoring ground truth. Do not use outside knowledge.

Return exactly one JSON object with one boolean field and no other text:
\{"correct": true\}
or
\{"correct": false\}
\end{flushleft}
\end{promptbox}

\FloatBarrier

\subsection{Hyperparameters}
\label{app:hyperparameters}

Table~\ref{tab:hyperparameters} lists the component-study settings for
\ours{} and the semantic judge. It does not impose the same decoding or retrieval
configuration on every baseline. In particular, BGE-M3, hybrid retrieval,
and cross-encoder reranking describe our pipeline; the localization study
uses MiniLM, and the HaluMem baseline harnesses retain their configured
embedding models. Historical component studies specify their own
budgets and controls alongside their results.
Our serving stack is developed on SGLang~\citep{zheng2024sglang}.
The recorded baseline settings include the following: A-MEM retrieves the top
$k=10$ notes per query; MemoryOS caps short-term memory at 5 turns and
mid-term memory at 2{,}000 entries; LightMem compresses with rate $r=0.6$
and admits turns into its short-term buffer at a threshold of
$\mathrm{th}=512$ tokens.

\begin{table}[h]
\centering
\caption{Component-study configuration of \ours{} and the semantic judge.
Main-table settings and individual diagnostic studies may differ.}
\label{tab:hyperparameters}
\small
\begin{tabular}{ll}
\toprule
\textbf{Category} & \textbf{Setting} \\
\midrule
\multicolumn{2}{l}{\emph{Default decoding (inference / construction / judge)}} \\
Temperature & 0 \\
Top-$p$ & 1 \\
Random seed & 42 \\
Inference max output tokens & 512 \\
Construction max output tokens & 16{,}000 \\
Judge max output tokens & 8{,}192 \\
Thinking mode & Disabled \\
\midrule
\multicolumn{2}{l}{\emph{Retrieval (ours)}} \\
Embedding model & BGE-M3 \\
Cross-encoder & \texttt{bge-reranker-v2-m3} \\
Summary candidates $k_{\mathrm m}$ & 40 \\
\midrule
\multicolumn{2}{l}{\emph{Construction (ours)}} \\
Segment size & $\le$48 sources or 10{,}000 source tokens \\
Source grouping & Adjacent canonical units in pairs \\
\midrule
\multicolumn{2}{l}{\emph{Server-side execution}} \\
Hardware & 8$\times$ NVIDIA H20 (96\,GB) \\
Host memory & 1.9\,TB \\
CPU & 2$\times$ Intel Xeon Platinum 8457C \\
\bottomrule
\end{tabular}
\end{table}

\FloatBarrier

\subsection{Agent Memory Configuration}
\label{app:agent-memory-config}

\paragraph{Construction.}
Within each session, adjacent canonical source units are grouped in pairs
and segmented under the limits in Table~\ref{tab:hyperparameters}.
The construction model returns item bodies, source identifiers, and omission records.
The parser validates identifiers, removes omission labels for cited sources,
and records otherwise unaccounted sources.
Deterministic postprocessing attaches source metadata and extracts exact-value
strings, including numbers, units, and URLs, from each item body.

\paragraph{Memory reading.}
The $\operatorname{Read}$ operation in Equation~\ref{eq:memory-pipeline}
retrieves and assembles evidence as specified in Equation~\ref{eq:assembled-context}.
It first uses hybrid retrieval and cross-encoder reranking to select complete
memory summaries under target budget $\beta_{\mathrm m}$.
The source identifiers of the summaries retained
in $S_q$ define a deduplicated pool $\mathcal H_q$ of original source units.
The same query then retrieves and reranks up to $k_{\mathrm h}$ raw candidates
within this pool; an empty pool yields no raw candidates.
Summary rendering $A_{\mathrm m}$ takes the selected set $S_q$;
raw-window assembly $A_{\mathrm h}$ takes the query, raw candidates, and
budget $\beta_{\mathrm h}$. Algorithm~\ref{alg:agent-memory} specifies both
whole-item summary selection and raw-window assembly.
Budgets count the complete rendered evidence,
including timestamps and speaker labels. The highest-ranked summary is
retained in full if it alone exceeds the cap; subsequent non-fitting items
are skipped. Raw windows are verbatim contiguous source spans, admitted
only when the complete raw section fits its cap. Relevance ties follow
source and span order; each view is rendered chronologically.

\paragraph{Inference.}
The evidence $E_q$ returned by $\operatorname{Read}$ is passed to the inference
model, implementing $a=F_\theta(q,E_q)$ in Equation~\ref{eq:memory-pipeline}.
The prompt separates summaries, original evidence, question time, and the
question, followed by an explicit answer delimiter.
One generation produces the answer.
Selector-guided KV selection adds the forward pass described in
Section~\ref{sec:method-recompute}.

\paragraph{Complete procedure.}
Algorithm~\ref{alg:agent-memory} separates \textsc{ConstructMemory},
\textsc{Read}, and \textsc{Infer}. Construction updates the summary store
once per new segment while retaining the original history as text, yielding
the state $\mathcal D_t=(\mathcal M_t,\mathcal H_t)$ at query time.
\textsc{Read} returns $E_q$; \textsc{Infer} uses it in one answer-generation call.
The helper \textsc{RetrieveAndRerank} implements $R$ through hybrid search
and cross-encoder reranking over the supplied pool: $\mathcal M_t$ for
summaries, then $\mathcal H_q$ for source evidence. Here,
$\operatorname{Src}(m)$ resolves the source identifiers recorded during
construction to original units in $\mathcal H_t$; set union removes duplicates.
The operator $A_{\mathrm m}$ renders selected summaries, and
\textsc{AssembleRaw} implements $A_{\mathrm h}$, returning rendered raw
windows. Both $A_{\mathrm m}$ and $\operatorname{Render}$ order their inputs
chronologically and include source metadata; all budget checks count these
fully rendered inference-model tokens. The prompt $X_q$ makes explicit the
fixed instructions and serialization suppressed in $F_\theta(q,E_q)$.
For each represented source,
\textsc{ExtendIfFits} tests the two adjacent boundary spans in decreasing
reranker score and accepts at most one fitting extension per round; ties
follow source and span order.

\begin{algorithm}[t]
\caption{\ours{}: Memory Construction, Reading, and Answer Generation}
\label{alg:agent-memory}
\small
\begin{algorithmic}[1]
\Require Construction model $F_{\mathrm c}$, inference model $F_\theta$, instructions $\pi_{\mathrm c},\pi_{\mathrm i}$;
candidate limits $k_{\mathrm m},k_{\mathrm h}$; token budgets $\beta_{\mathrm m},\beta_{\mathrm h}$
\Ensure Updated summaries $\mathcal M$ on construction; evidence $E_q$ from \textsc{Read}; answer $a$ from \textsc{Infer}
\Function{ConstructMemory}{$\mathcal H_{\mathrm{new}},\mathcal M$}
  \For{each chronological segment $B_j$ of $\mathcal H_{\mathrm{new}}$}
    \State $\Delta\mathcal M_j \gets F_{\mathrm c}(\pi_{\mathrm c}\Vert B_j)$ \Comment{One construction-model generation}
    \State Validate source identifiers and attach metadata to $\Delta\mathcal M_j$
    \State $\mathcal M \gets \mathcal M\biguplus\Delta\mathcal M_j$ \Comment{Append complete items}
  \EndFor
  \State \Return $\mathcal M$ \Comment{Keep the original history as text}
\EndFunction
\Function{Read}{$q,\mathcal D_t;\beta$}
  \State $(\mathcal M_t,\mathcal H_t)\gets\mathcal D_t$; $(\beta_{\mathrm m},\beta_{\mathrm h})\gets\beta$
  \State $D_{\mathrm m}\gets\Call{RetrieveAndRerank}{q,\mathcal M_t,k_{\mathrm m}}$
  \State $S_q\gets\emptyset$
  \For{each item $m$ in $D_{\mathrm m}$, in decreasing relevance order}
    \If{$|A_{\mathrm m}(S_q\cup\{m\})|\leq\beta_{\mathrm m}$ \textbf{or} $m$ is the first item}
      \State $S_q\gets S_q\cup\{m\}$ \Comment{Retain whole items; skip other non-fitting items}
    \EndIf
  \EndFor
  \State $\mathcal H_q\gets\bigcup_{m\in S_q}\operatorname{Src}(m)$ \Comment{Source units cited by selected summaries}
  \State $D_{\mathrm h}\gets\Call{RetrieveAndRerank}{q,\mathcal H_q,k_{\mathrm h}}$
  \State \Return $E_q\gets A_{\mathrm m}(S_q)\Vert\Call{AssembleRaw}{q,D_{\mathrm h};\beta_{\mathrm h}}$ \Comment{Equation~\ref{eq:assembled-context}}
\EndFunction
\Function{AssembleRaw}{$q,D_{\mathrm h};\beta_{\mathrm h}$} \Comment{Implements $A_{\mathrm h}$}
  \State $R_q\gets\emptyset$
  \State Score each span $v_{ij}$ in each candidate source $i\in D_{\mathrm h}$ by $r(q,v_{ij})$
  \State $j_i^\star\gets\arg\max_j r(q,v_{ij})$ and $p_i\gets r(q,v_{i j_i^\star})$ for each source $i$
  \For{each source $i$ in decreasing $p_i$}
    \If{$|\operatorname{Render}(R_q\cup\{v_{i j_i^\star}\})|\leq\beta_{\mathrm h}$}
      \State $R_q\gets R_q\cup\{v_{i j_i^\star}\}$ \Comment{Initialize $W_i=[j_i^\star,j_i^\star]$}
    \EndIf
  \EndFor
  \Repeat
    \State $R_{\mathrm{old}}\gets R_q$
    \For{each source $i$ represented in $R_q$, in the same priority order}
      \State $R_q\gets\Call{ExtendIfFits}{R_q,i,q,\beta_{\mathrm h}}$
    \EndFor
  \Until{$R_q=R_{\mathrm{old}}$}
  \State \Return $\operatorname{Render}(R_q)$ \Comment{Chronologically ordered raw windows}
\EndFunction
\Function{Infer}{$q,\mathcal D_t$}
  \State $E_q\gets\Call{Read}{q,\mathcal D_t;(\beta_{\mathrm m},\beta_{\mathrm h})}$
  \State $X_q\gets\pi_{\mathrm i}\Vert E_q\Vert q$
  \State \Return $a\gets F_\theta(X_q)$ \Comment{One generation; KV execution in Algorithm~\ref{alg:kv-reuse}}
\EndFunction
\end{algorithmic}
\end{algorithm}

\FloatBarrier

\clearpage
\section{Supplementary Evaluation Details}
\label{app:supplementary-experiments}
\raggedbottom

This appendix details the persistent-cache accounting and execution-cost analysis in
Section~\ref{sec:experiments}.

\subsection{Persistent KV Storage Accounting}
\label{app:exp-pool}
Figure~\ref{fig:compression} converts memory-pool token counts into
persistent cache capacity for each inference model, including target KV and
selector keys for FlashMem. Raw-history and memory
counts use the corresponding inference-model tokenizer. MemoryOS counts one
page per source conversation record to avoid duplicating the same record
across storage tiers. Partial pools are completed using the mean tokens
per completed sample and the full sample count. Missing pools use the
mean memory/raw ratio from available pools for the same dataset and
method, falling back to the same model and method.

For a pool containing $N_\theta$ target-model tokens, target KV occupies
$N_\theta b_\theta$ bytes. Under BF16, $b_\theta$ is 147,456 for
Qwen3-8B, 188,416 for GLM-4.5-Air, and 70,272 for Kimi-K2.6 with
compressed MLA. FlashMem additionally retains the selector's keys at layers
$\mathcal{L}$ for all cached selector tokens, not only the positions selected
for recomputation. Its total persistent capacity is
\[
C_{\mathrm{FlashMem}} = N_\theta b_\theta + N_\phi b_\phi,
\qquad
b_\phi = 2|\mathcal{L}|H_{\phi,\mathrm{KV}}d_\phi,
\]
where $N_\phi$ uses the selector tokenizer, $H_{\phi,\mathrm{KV}}$ is its
number of KV heads, and the factor of two is the BF16 bytes per element.
Only keys are retained for the selector. For Qwen2.5-0.5B with the later
12 layers, two KV heads, and head dimension 64, $b_\phi=3{,}072$ bytes
per selector token.

Figure~\ref{fig:compression} estimates the selector term using
$N_\phi\approx N_\theta$, giving
$C_{\mathrm{FlashMem}}\approx N_\theta(b_\theta+3{,}072)$.
This equal-token-count approximation yields the extra storage ratios in
Table~\ref{tab:selection-cost}: 2.08\%, 1.63\%, and 4.37\% for the three
targets, respectively; actual overhead scales with $N_\phi/N_\theta$.
The table isolates this component, which is also included in Figure~\ref{fig:compression}.
Raw-history caching and the other memory methods use target KV only.
For $N_{\mathrm{raw}}$ raw-history tokens, the FlashMem reduction is therefore
$1-C_{\mathrm{FlashMem}}/(N_{\mathrm{raw}}b_\theta)$, rather than the
memory/raw token reduction alone. Capacities are reported in GiB
($2^{30}$ bytes); raw text and retrieval indices remain stored separately.

\subsection{Break-even with Recomputation}
\label{app:cost-recomputation-projection}

\paragraph{Cumulative cost and break-even query count.}
Consider a fixed collection of conversations whose memory is constructed
once and reused for subsequent queries. Let $Q\in\mathbb Z_{\geq 0}$ be
the total number of queries served over this collection, $B_m\geq 0$ the
one-time construction cost of method $m$, and $c_{m,q}\geq 0$ its cost
of inference for query $q$. The cumulative cost is
\begin{equation}
 C_m(Q)=B_m+\sum_{q=1}^{Q}c_{m,q}.
 \label{eq:cumulative-query-cost}
\end{equation}
For the projection, we hold the mean per-inference cost $c_m$ fixed as $Q$
varies, giving $C_m(Q)=B_m+Qc_m$. Raw RAG is the reference method,
with no memory-construction cost, $B_0=0$, and mean inference cost $c_0>0$,
so $C_0(Q)=Qc_0$. The cumulative savings relative to raw RAG are
\begin{equation}
 S_m(Q)=C_0(Q)-C_m(Q)=Q(c_0-c_m)-B_m.
 \label{eq:cumulative-query-savings}
\end{equation}
Thus construction is amortized when recurring query savings cover its
initial cost, i.e., $S_m(Q)\geq 0$. For $B_m>0$, define the break-even
threshold on the continuous cost curves by
\begin{equation}
 Q_m^*:=\inf\{x\geq 0:B_m+xc_m\leq xc_0\}
 =\begin{cases}
   \displaystyle\frac{B_m}{c_0-c_m}, & c_m<c_0,\\[4pt]
   +\infty, & c_m\geq c_0,
  \end{cases}
 \label{eq:cost-break-even}
\end{equation}
where $\inf\emptyset=+\infty$. A finite $Q_m^*$ is the intersection
of the two curves; method $m$ is strictly cheaper for $Q>Q_m^*$.
When $Q_m^*$ is finite, the smallest integer query count with
$C_m(Q)\leq C_0(Q)$ is
$\lceil Q_m^*\rceil$, and the first strictly cheaper count is
$\lfloor Q_m^*\rfloor+1$. The figures report the continuous threshold,
rounded to the nearest query. For $Q>0$, the normalized cumulative cost is
\begin{equation}
 r_m(Q)=\frac{C_m(Q)}{C_0(Q)}
       =\frac{B_m}{Qc_0}+\frac{c_m}{c_0},
 \label{eq:normalized-cumulative-cost}
\end{equation}
with $r_m(Q)\leq 1$ indicating that construction has been amortized.

\paragraph{Cost units and workload.}
We instantiate this model using the rounded base Qwen3-8B/LoCoMo entries
in Table~\ref{tab:main-multibackbone}. Costs are token-equivalent units,
with executed prefill and output tokens weighted equally. Let $b_m$ be the sum of
the reported construction input and output counts. Under the assumption
that these counts are per-conversation means, we use $B_m=10b_m$ for the
10-conversation collection. Inference input and output counts determine
$c_m$, with $c_0=3{,}622$ for raw RAG. The evaluated workload contains
$Q_{\mathrm{eval}}=1{,}540$ queries in total; a method amortizes
construction within this workload if $Q_m^*\leq Q_{\mathrm{eval}}$.
The collection is held fixed as $Q$ increases, with no further memory
construction or updates included in this projection.

\begin{figure}[!t]
  \centering
  \includegraphics[width=\linewidth]{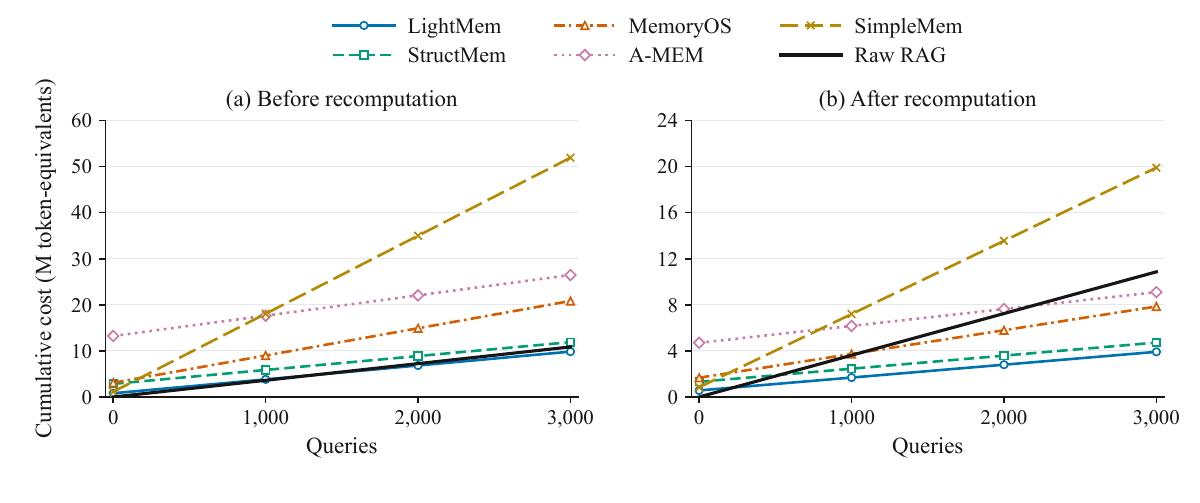}
  \caption{\textbf{Cumulative cost before and after recomputation.}
  LoCoMo, Qwen3-8B, under the conditional cost model described here.
  The panels share the query range but use different vertical scales.
  Colors identify methods consistently across panels. The black line is raw RAG;
  each intersection marks $Q_m^*$, beyond which the method costs less.
  Query counts beyond the 1,540-question workload extrapolate constant
  mean inference cost.}
  \label{fig:recomputation-breakeven}
\end{figure}

\paragraph{Applying our recomputation to other memory pipelines.}
Figure~\ref{fig:recomputation-breakeven} compares five external pipelines
using the construction-prefill projections in
Figure~\ref{fig:build-qa-efficiency}(a), with 30\% recomputation for these pipelines.
Let $P_m$ and $P'_m=0.3P_m$ denote
construction-prefill token counts, treated as per-conversation quantities,
before and after recomputation, and $t_m$ and $t'_m$ the reported mean
per-round answer-generation times. We compare the baseline with construction reuse
alone and with a combined construction-and-inference projection, assuming
the execution measurements apply to the same workload as the base costs:
\[
 C_m^{\mathrm{constr}}(Q)=\widetilde B_m+Qc_m,\qquad
 \widetilde C_m(Q)=\widetilde B_m+Q\widetilde c_m,
\]
where $\widetilde B_m=B_m-10(P_m-P'_m)$ and
$\widetilde c_m=c_m(t'_m/t_m)$. The construction-only case leaves inference cost
unchanged; the combined case assumes that the answer-generation latency ratio transfers
to the token-equivalent inference-cost proxy. Construction output is unchanged,
and common-prefix hits are not counted again.

\paragraph{Break-even outcomes.}
Under the combined projection, the number of methods with finite
crossings increases from two to four. MemoryOS and A-MEM newly become
amortizable; LightMem and StructMem already have finite crossings and
reach them earlier. Within the 1,540-query workload, the number breaking
even rises from one to three: LightMem, StructMem, and MemoryOS, with normalized
costs of 0.41, 0.55, and 0.87. A-MEM needs more queries, remaining
at 1.25 within the workload. SimpleMem still has no finite
crossing because its projected inference cost is about 6,357 units, above
raw RAG's 3,622.

\paragraph{The role of recurring query savings.}
Construction reuse alone reduces the LightMem and StructMem crossings
to approximately 935 and 2,191 queries; only LightMem falls below
raw RAG at 1,540 queries. It cannot create a finite crossing when a
method's inference cost remains higher than raw RAG's. The base \ours{}
configuration already crosses at about 258 queries and costs
0.42$\times$ raw RAG at this workload; the before/after comparison here is restricted to the five external
pipelines with construction-prefill projections.

\paragraph{Scope of the projection.}
The recomputation curves are conditional cost projections. Scaling query
cost by the mean answer-generation latency ratio assumes proportional changes in these
two quantities; it does not measure a reduction in logical inference tokens
or monetary cost. The projection uses the reported construction totals,
assumes the per-conversation aggregation and workload correspondence
specified above, omits additional cache setup cost, and keeps raw RAG
unaccelerated. Query counts beyond $Q_{\mathrm{eval}}$ extrapolate the
same mean inference costs. The break-even thresholds therefore describe this
cost model for a fixed collection rather than measured end-to-end lifecycle savings.
\FloatBarrier

\FloatBarrier

\clearpage
\section{Metric Definitions for the Motivation}
\label{app:motivation-studies}

\subsection{First-Gold Mean Reciprocal Rank}
\label{app:exploration}

\paragraph{Retrieval units and gold evidence.}
Figure~\ref{fig:motivation-retriever-gap} ranks raw turns and LightMem
fact entries in separate pools within each LoCoMo conversation. A raw turn
is \emph{gold} if annotated as evidence for the question; an entry is gold
if its recorded source turn is annotated. Multiple entries can share a
gold source. This criterion measures source-linked localization, without
guaranteeing that an entry retains the answer-relevant details.

\paragraph{Ranking.}
BM25 uses lexical matching with $k_1=2.2$, $b=0.75$, and a fixed stopword
list~\citep{robertson2009bm25}. Dense retrieval uses cosine similarity
between question and unit embeddings from the same MiniLM sentence
encoder~\citep{reimers2019sentence}. Hybrid retrieval uses reciprocal
rank fusion~\citep{cormack2009rrf}, assigning each unit score
$1/(60+r_{\mathrm{dense}})+1/(60+r_{\mathrm{BM25}})$.
Here, the two ranks are one-based; all rankings use fixed tie-breaking.

\paragraph{Metric and aggregation.}
For question $q$, let $r_q$ be the one-based rank of the first gold unit
in the retrieved list. First-gold mean reciprocal rank (MRR) is
\begin{equation}
\operatorname{MRR}(\mathcal Q)
  = \frac{1}{|\mathcal Q|}\sum_{q\in\mathcal Q}\operatorname{RR}(q),
\qquad
\operatorname{RR}(q)=
\begin{cases}
1/r_q, & \text{if a gold unit is retrieved},\\
0, & \text{otherwise}.
\end{cases}
\label{eq:first-gold-mrr}
\end{equation}
The set $\mathcal Q$ contains the questions for a representation, retriever,
and distance group; higher MRR indicates earlier gold retrieval. Evidence
distance is the session-index gap from the final session to the earliest
annotated gold evidence, grouped into 1--5, 6--10, 11--15, 16--20, 21--25,
and 26--31 sessions. The raw-turn and fact-entry cohorts contain 1{,}533
and 1{,}531 category 1--4 questions. Group membership, pool size, and gold
multiplicity can differ, so the comparisons are descriptive.

\subsection{Token Surprisal and Its Concentration}
\label{app:exp-entropy}

\paragraph{History units and scoring context.}
Figure~\ref{fig:history-surprisal} uses 10 LoCoMo conversations,
500 LongMemEval-S question-specific haystacks, and 20 HaluMem-Medium user
histories. Turns are serialized as \texttt{\{speaker\}: \{text\}} and
joined by newlines, without chat templates, padding, or control tokens.
Frozen Qwen3-8B in \texttt{bf16} scores each tokenized history
$H=(x_1,\ldots,x_N)$ with teacher forcing and no generation. Each chunk
contains up to 2{,}048 new tokens plus the preceding chunk's last token
when available. Model state is otherwise reset, so each token sees only
its chunk prefix, not the entire preceding history.

\paragraph{Token surprisal.}
Following the token-level self-information measure of
\citet{li2023compressing}, the surprisal of observed token $x_i$ is
\begin{equation}
s_i=-\log_2 p_\theta(x_i\mid c_i),
\label{eq:token-surprisal}
\end{equation}
where $p_\theta$ is the next-token distribution and $c_i$ the visible
prefix, including the carried token. Less predictable tokens have higher
surprisal, measured in bits. Without an inserted beginning-of-sequence
token, the first history token is unscored; every later token is scored
once. All fractions and sums use the scored set $\mathcal I$, with
$N_s=|\mathcal I|$.

\paragraph{Concentration curve and 90\% coverage.}
Sort a history's scored values in descending order,
$s_{(1)}\ge\cdots\ge s_{(N_s)}$. For positive total surprisal and
$r\in[0,1]$, define
\begin{equation}
C(r)=\frac{\sum_{j=1}^{\lceil rN_s\rceil}s_{(j)}}
            {\sum_{i\in\mathcal I}s_i},\qquad C(0)=0.
\label{eq:cumulative-surprisal}
\end{equation}
Thus, $C(r)$ is the surprisal share carried by the highest-scoring fraction
$r$ of tokens, using scores from their original contexts. An individual
history's 90\% coverage is the smallest $k/N_s$ with $C(k/N_s)\ge0.9$.
The figure plots the unweighted mean of $C(r)$ across histories on a
uniform 100-point grid, with a 25th--75th percentile band. Its legend's
$r_{90}$ is the 0.9 crossing of the \emph{mean curve}, linearly
interpolated between grid points, rather than the mean of per-history
thresholds. These measures describe model-dependent predictability;
they do not guarantee evidence preservation after token removal.

\clearpage
\clearpage
\section{KV Reuse: Implementation and Cost}
\label{app:tokenizer-alignment}

This appendix details selector scoring, top-$k$ selection, cross-tokenizer alignment,
and the resulting selective KV updates.

\subsection{KV Reuse Procedure}
\label{app:kv-reuse-procedure}

Algorithm~\ref{alg:kv-reuse} gives the shared procedure for construction and
inference calls. As in Section~\ref{sec:method-kv}, $I$ denotes selected target
positions and $\mathcal R$ their eligible candidate set.
For execution, $\mathcal U$ contains mandatory or uncached positions,
$\mathcal P$ contains directly reusable positions, and
$\mathcal S=I\cup\mathcal U$ contains all positions processed by the target.
Persistent target-cache entries are denoted by $\mathcal E$. Loading the
entries used by one call forms the assembled call-local cache
$KV^{\mathrm{cached}}$; selective updates produce $KV^{\mathrm{updated}}$.
The target has $L_\theta$ layers. Each target cache entry records a segment $g$'s per-layer KV rows and
original preceding text $\gamma_0(g)$; $\gamma_X(g)$ is its preceding text
in the current prompt. For summary entries, $\gamma_0(g)$ is the fixed
inference instruction. Compatible entries must match the model checkpoint,
tokenizer, positional encoding, and cache format. Mandatory inputs and
cache misses enter $\mathcal U$; inference calls include raw evidence,
assembly metadata, and the query suffix in this set.
Among other positions, matching preceding text permits direct reuse in
$\mathcal P$; changed text produces candidates $\mathcal R$.
A match is exact only for states originally obtained by full prefill;
entries inherited from approximate execution remain approximate.

\paragraph{Selector-key preparation and scoring.}
During the same offline stage that builds a chunk's target KV cache,
we encode its text with $F_\phi$ and retain selector keys only at layers
$\mathcal L$. These keys are stored alongside the corresponding target
entry as a separate model-specific cache. A missing selector-key entry must be prepared before that
chunk can be scored; the cache-hit cost analysis assumes this preparation
has already occurred. Online, the selector processes only task text $\tau$.
For inference, $\tau$ is the user question; for construction, it is a
single-sentence question expressing the task objective. This question guides
selection, while the target prompt $X$ retains the full construction instructions.
For scoring, the assembled chunk keys and task queries use a consistent
position convention, with the task located after the scored chunks.
The corresponding RoPE rotation is adjusted at each scoring layer;
this aligns coordinates without adding cross-chunk context to the
cached representations.
Let $m_{\mathrm d}$ and $n_{\mathrm d}$ be the numbers of task tokens and
assembled cached selector tokens, respectively. The selector has $H_\phi$ query
heads of query--key dimension $d_\phi$. At layer $\ell$, let
$Q_{\phi,h}^{(\ell)}\in\mathbb R^{m_{\mathrm d}\times d_\phi}$ contain
the task queries and $K_{\phi,h}^{(\ell)}\in\mathbb R^{n_{\mathrm d}\times d_\phi}$
contain the aligned cached keys associated with query head $h$.
For grouped-query attention, this association uses the corresponding
KV head without materializing repeated keys. We expand
Equation~\ref{eq:draft-query-scoring} into attention weights and token scores:
\begin{equation}
\begin{aligned}
 A_{\phi,h}^{(\ell)}
 &=\operatorname{softmax}_{\mathrm{row}}\!\left(
 \frac{Q_{\phi,h}^{(\ell)}(K_{\phi,h}^{(\ell)})^\top}{\sqrt{d_\phi}}
 \right),\\
 s_\phi(j)
 &=\frac{1}{|\mathcal L|H_\phi m_{\mathrm d}}
 \sum_{\ell\in\mathcal L}\sum_{h=1}^{H_\phi}
 \sum_{u=1}^{m_{\mathrm d}}A_{\phi,h}^{(\ell)}[u,j],
 \qquad j=1,\ldots,n_{\mathrm d}.
\end{aligned}
\label{eq:draft-selection}
\end{equation}
Each row is normalized over all assembled cached keys, before eligibility
filtering. These products are used only for scoring: cached document keys
and values do not participate in the selector's online hidden-state propagation.

\paragraph{Selection and tokenization.}
\textsc{AlignToSelector} maps eligible target positions $\mathcal R$ to
cached selector-token positions $\mathcal R_{\mathrm d}$ through source-text
offsets. We set $k=\lfloor\rho|\mathcal R_{\mathrm d}|\rfloor$ and select
the $k$ highest-scoring candidates to obtain
$I_{\mathrm d}\subseteq\mathcal R_{\mathrm d}$.
\textsc{AlignToTarget} maps their text intervals to overlapping
eligible target tokens, yielding $I\subseteq\mathcal R$
(Section~\ref{app:cross-tokenizer-mapping}). Mandatory positions do not
consume this budget. Different token boundaries can change the
realized target-token fraction, reported as $|I|/|\mathcal R|$ for
nonempty $\mathcal R$. The selected set is shared across target layers.

\paragraph{Positional alignment and cache updates.}
For rotary positional embeddings, a cached key $k^{(\ell)}_0$ originally
encoded at position $p_0$ is moved to position $p$ by
\begin{equation}
\widetilde{k}^{(\ell)}_{p}=R(p)R(p_0)^{-1}k^{(\ell)}_0,
\qquad
\widetilde{v}^{(\ell)}_{p}=v^{(\ell)}_0,
\label{eq:position-alignment}
\end{equation}
where $R(p)$ is the rotary transformation applied per head.
Appendix~\ref{app:rope-correction} gives its derivation and conditions. Under the same
RoPE convention, this changes the stored key's explicit positional rotation;
it does not recover interactions with the new preceding context.
The target initializes active positions $\mathcal S=I\cup\mathcal U$
from its own embeddings and updates them at each layer, with causal attention
over the assembled cache. Selected positions still attend to unrecomputed
cached states, so this execution remains approximate. Updates affect only the
call-local cache; persistent entries remain unchanged.
Construction and inference calls use the same selector selection, alignment,
and sparse-update operations with their respective target model and prompt.

\begin{figure}[htbp]
\centering
\includegraphics[width=\linewidth]{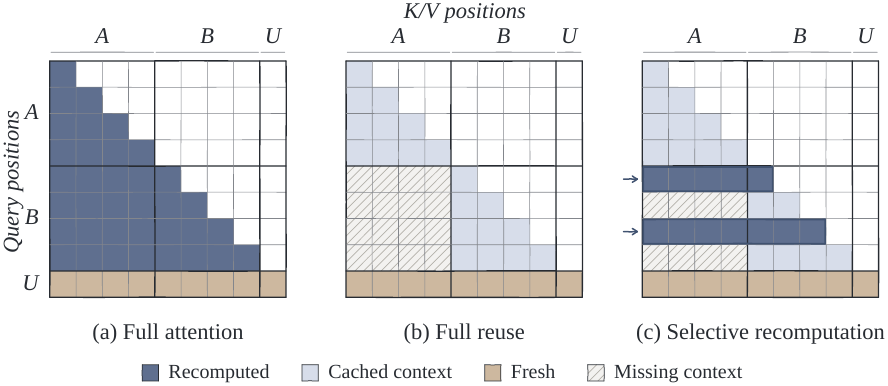}
\caption{Attention with independently cached segments $A$ and $B$ and fresh
input $U$. Direct reuse omits interactions from $B$ to $A$ (hatching);
selective recomputation reevaluates selected query rows over their causal
context. Fresh input $U$ is processed in full in every setting. Cached
blocks depict their original encoding context.}
\label{fig:attention-recomputation}
\end{figure}

\begin{algorithm}[!htbp]
\caption{\ours{}: KV Reuse with a Lightweight Selector for Construction and Inference Calls}
\label{alg:kv-reuse}
\small
\begin{algorithmic}[1]
\Require Assembled prompt $X$; task text $\tau$; mandatory-input segments;
target $F_\theta$, selector $F_\phi$; target entries $\mathcal E$; selector-key entries $\mathcal E_\phi$; ratio $\rho\in[0,1]$
\Ensure Generated output $y$ (answer $a$ for inference) and call-local target cache $KV^{\mathrm{updated}}$
\State $\mathcal P\gets\emptyset$; $\mathcal R\gets\emptyset$; $\mathcal U\gets\emptyset$
\For{each segment $g$ of $X$, occupying target positions $J_g$}
  \If{$g$ is a mandatory input or no compatible entry $\mathcal E[g]$ exists}
    \State $\mathcal U\gets\mathcal U\cup J_g$ \Comment{Mandatory inputs and cache misses}
  \ElsIf{$\gamma_0(g)=\gamma_X(g)$}
    \State $\mathcal P\gets\mathcal P\cup J_g$ \Comment{Exact context match}
  \Else
    \State $\mathcal R\gets\mathcal R\cup J_g$ \Comment{Unchanged text, changed context}
  \EndIf
\EndFor
\State $I\gets\emptyset$
\If{$\mathcal R\neq\emptyset$}
  \State Prepare missing chunk keys in $\mathcal E_\phi$ at layers $\mathcal L$
  \State $\mathcal R_{\mathrm d}\gets\Call{AlignToSelector}{X,\mathcal R,\mathcal E_\phi}$
  \State $K_\phi\gets\Call{AssembleSelectorKeys}{X,\mathcal E_\phi,\mathcal L}$
  \State $Q_\phi\gets\Call{QueryPrefill}{F_\phi,\tau,\mathcal L}$ \Comment{Encode task text only}
  \State Align $Q_\phi,K_\phi$ to the scoring positions
  \State $s_\phi\gets\Call{ScoreCachedKeys}{Q_\phi,K_\phi}$ \Comment{Equations~(\ref{eq:draft-query-scoring}) and~(\ref{eq:draft-selection})}
  \State $k\gets\lfloor\rho|\mathcal R_{\mathrm d}|\rfloor$
  \State $I_{\mathrm d}\gets\Call{TopK}{s_\phi,\mathcal R_{\mathrm d},k}$
  \State $I\gets\Call{AlignToTarget}{I_{\mathrm d},\mathcal E_\phi,X}\cap\mathcal R$
\EndIf
\State $\mathcal S\gets I\cup\mathcal U$ \Comment{Mandatory inputs include the final prompt position}
\State $KV^{\mathrm{cached}}\gets\Call{LoadTargetRows}{\mathcal E,\mathcal P\cup\mathcal R}$
\State $\{(\widetilde K_\theta^{(\ell)},\widetilde V_\theta^{(\ell)})\}_{\ell=1}^{L_\theta}
  \gets\Call{AlignToPrompt}{KV^{\mathrm{cached}},X}$
  \Comment{Equation~(\ref{eq:position-alignment}); values unchanged}
\State $H[\mathcal S]\gets\operatorname{Embed}_\theta(X[\mathcal S])$
\For{$\ell=1,\ldots,L_\theta$}
  \State $(K_{\theta,\mathrm{new}}^{(\ell)},V_{\theta,\mathrm{new}}^{(\ell)})\gets
    \Call{TargetKV}{\ell,H[\mathcal S],\mathcal S}$
  \State $(\widehat K_\theta^{(\ell)},\widehat V_\theta^{(\ell)})\gets
    (\widetilde K_\theta^{(\ell)},\widetilde V_\theta^{(\ell)})$ \Comment{Aligned cached rows}
  \State $(\widehat K_\theta^{(\ell)}[\mathcal S],\widehat V_\theta^{(\ell)}[\mathcal S])\gets
    (K_{\theta,\mathrm{new}}^{(\ell)},V_{\theta,\mathrm{new}}^{(\ell)})$
  \State $H[\mathcal S]\gets\Call{TargetLayer}{\ell,H[\mathcal S],\widehat K_\theta^{(\ell)},\widehat V_\theta^{(\ell)},\mathcal S}$
    \Comment{Causal attention}
\EndFor
\State $KV^{\mathrm{updated}}\gets\{(\widehat K_\theta^{(\ell)},\widehat V_\theta^{(\ell)})\}_{\ell=1}^{L_\theta}$
\State $y\gets\Call{Decode}{F_\theta,H[|X|],KV^{\mathrm{updated}}}$
\State \Return $(y,KV^{\mathrm{updated}})$ \Comment{Persistent entries remain unchanged}
\end{algorithmic}
\end{algorithm}

\FloatBarrier

\subsection{RoPE Correction}
\label{app:rope-correction}
When independently cached chunks are assembled into a new prompt, their
keys must use the positions assigned by the assembled sequence. We first
show that successive rotary positional transformations compose by adding
their position offsets, then derive the correction and illustrate it with
a two-chunk example.

\paragraph{Definition.}
Let $\bar k\in\mathbb R^d$ denote the rotary coordinates of an unrotated
key, where $d$ is even. We write adjacent coordinate pairs for clarity;
a split-half implementation is equivalent up to a fixed permutation.
For a fixed frequency schedule, define
\begin{equation}
 \theta_i=b^{-2(i-1)/d},\quad i=1,\ldots,d/2,
 \qquad
 \boldsymbol\theta=(\theta_1,\theta_1,\ldots,\theta_{d/2},\theta_{d/2}),
\end{equation}
where $b$ is the model's RoPE base (conventionally $10{,}000$).
Define the pairwise rotation operator
\begin{equation}
 J\bar k=(-\bar k_2,\bar k_1,-\bar k_4,\bar k_3,\ldots,
           -\bar k_d,\bar k_{d-1}),
 \qquad J^2\bar k=-\bar k.
\end{equation}
The rotary encoding at position $s$ is
\begin{equation}
 \operatorname{RoPE}(\bar k,s)
 =\bar k\odot\cos(s\boldsymbol\theta)
  +(J\bar k)\odot\sin(s\boldsymbol\theta)
 =R(s)\bar k,
 \label{eq:rope-definition}
\end{equation}
where $\odot$ denotes elementwise multiplication and $R(s)$ is the
corresponding block-diagonal rotation matrix. Sine and cosine act
coordinatewise. Their entries are identical within each coordinate pair,
so multiplication by either vector commutes with $J$.

\paragraph{Composition of position offsets.}
Let $c_j=\cos(s_j\boldsymbol\theta)$ and
$t_j=\sin(s_j\boldsymbol\theta)$ for $j\in\{1,2\}$.
After the first transformation,
$k'=\bar k\odot c_1+(J\bar k)\odot t_1$, and hence
$Jk'=(J\bar k)\odot c_1-\bar k\odot t_1$.
Applying the second transformation gives
\begin{equation}
\begin{aligned}
 \operatorname{RoPE}(k',s_2)
 &=k'\odot c_2+(Jk')\odot t_2\\
 &=\bar k\odot c_1\odot c_2
   +(J\bar k)\odot t_1\odot c_2\\
 &\quad +(J\bar k)\odot c_1\odot t_2
   -\bar k\odot t_1\odot t_2\\
 &=\bar k\odot(c_1\odot c_2-t_1\odot t_2)
   +(J\bar k)\odot(t_1\odot c_2+c_1\odot t_2)\\
 &=\bar k\odot\cos((s_1+s_2)\boldsymbol\theta)
   +(J\bar k)\odot\sin((s_1+s_2)\boldsymbol\theta)\\
 &=\operatorname{RoPE}(\bar k,s_1+s_2).
\end{aligned}
\label{eq:rope-composition}
\end{equation}
The penultimate equality follows from the sine and cosine addition
identities. Thus $R(s_2)R(s_1)=R(s_1+s_2)$ and
$R(s)^{-1}=R(-s)$.

\paragraph{Correcting a cached key.}
Suppose $k_{p_0}=R(p_0)\bar k$ was cached at position $p_0$ and is now
placed at position $p$. Removing the old rotation and applying the new
one yields
\begin{equation}
 \widetilde k_p
 =R(p)R(p_0)^{-1}k_{p_0}
 =R(p-p_0)k_{p_0}
 =R(p)\bar k.
 \label{eq:rope-relocation}
\end{equation}
For a query $q_u=R(u)\bar q$ at position $u$, orthogonality gives
\begin{equation}
 q_u^\top\widetilde k_p
 =\bar q^\top R(u)^\top R(p)\bar k
 =\bar q^\top R(p-u)\bar k,
\end{equation}
which restores the relative positional rotation for the new coordinates.
Values and nonrotary coordinates remain unchanged.

\paragraph{Example.}
Use one-based positions and consider the assembled sequence
$X[1:8]=[S;C_1;C_2]$, where the system prefix $S$ occupies position 1,
$C_1$ occupies positions $[2,3,4]$, and $C_2$ occupies positions
$[5,6,7,8]$. During independent preprocessing, each chunk follows the
same prefix: $[S;C_1]$ assigns $C_1$ positions $[2,3,4]$, whereas
$[S;C_2]$ assigns $C_2$ positions $[2,3,4,5]$.
When assembling their caches after a single copy of $S$, the positions
of $C_1$ are unchanged. Every key of $C_2$ moves forward by three:
\begin{equation}
 (p_0,p)\in\{(2,5),(3,6),(4,7),(5,8)\},
 \qquad \widetilde k_p=R(3)k_{p_0}.
\end{equation}
The same correction is applied at each layer and attention head, using
the corresponding model's rotary parameters.

\paragraph{Application and scope.}
Target keys and selector keys use their respective models' rotations,
and task queries are aligned to the same scoring coordinates as the keys
they attend to. Updates use request-local buffers, preserving persistent
cache entries. The constant-offset identity assumes that the old and new
encodings use the same fixed frequency schedule. If the schedule changes,
use $R_{\rm new}(p)R_{\rm old}(p_0)^{-1}$ instead.
This correction changes the explicit positional rotation of a stored
key; it does not reconstruct hidden-state dependencies on the new
preceding context and therefore does not make independently cached
states equivalent to a full prefill of the assembled prompt.

\subsection{Selection Across Different Tokenizers}
\label{app:cross-tokenizer-mapping}

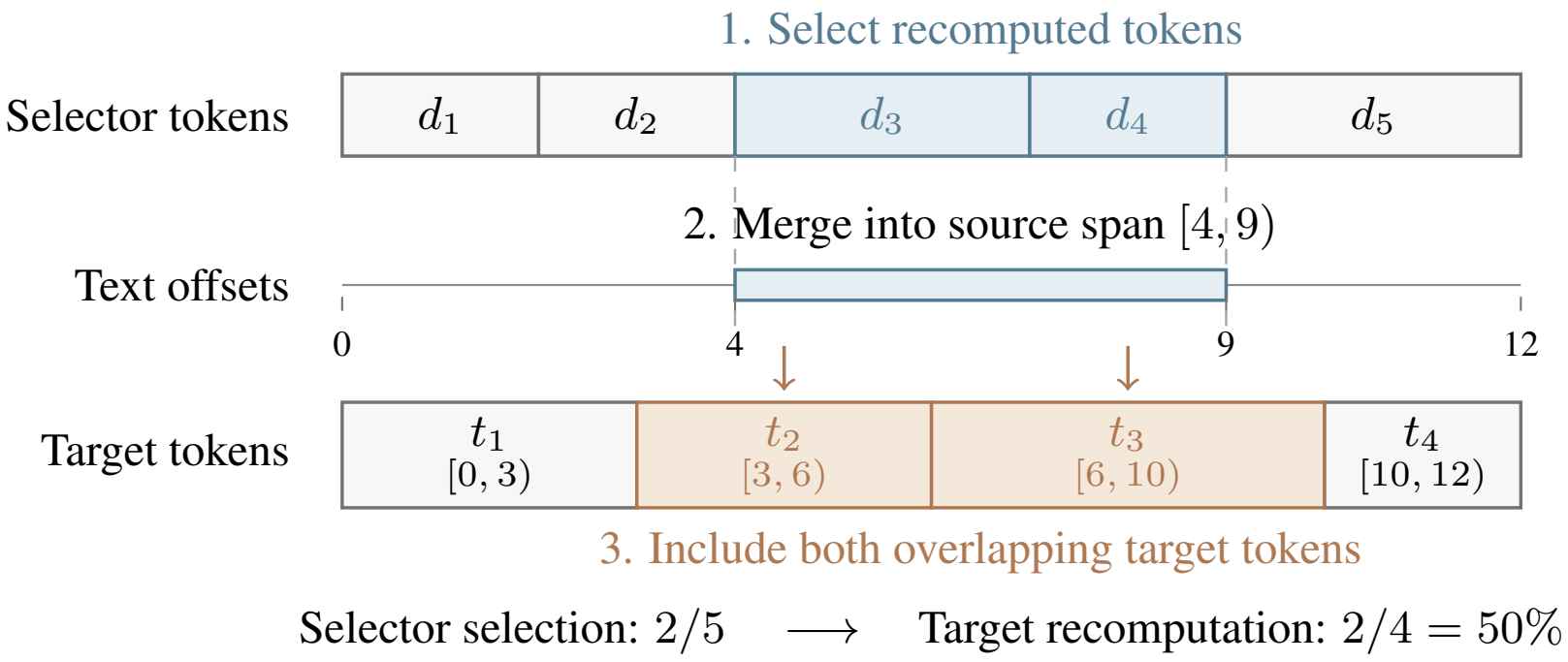
\begin{figure}[!htbp]
\centering
\begingroup
\definecolor{alignblue}{HTML}{547B92}
\definecolor{alignorange}{HTML}{AE7952}
\definecolor{alignbluefill}{HTML}{E5EEF2}
\definecolor{alignorangefill}{HTML}{F4E8DB}
\begin{tikzpicture}[x=0.67cm,y=0.8cm,font=\small,
  outline/.style={line width=0.65pt,line join=miter},
  guide/.style={dashed,black!35,line width=0.45pt}]
  \node[anchor=east,align=right] at (-0.35,3.25) {Selector tokens};
  \node[anchor=east,align=right] at (-0.35,1.8) {Text offsets};
  \node[anchor=east,align=right] at (-0.35,0.35) {Target tokens};
  \foreach \a/\b/\j in {0/2/1,2/4/2,9/12/5} {
    \fill[black!3] (\a,2.9) rectangle (\b,3.6);
    \draw[outline,black!55] (\a,2.9) rectangle (\b,3.6);
    \node at ({(\a+\b)/2},3.25) {$d_{\j}$};
  }
  \foreach \a/\b/\j in {4/7/3,7/9/4} {
    \fill[alignbluefill] (\a,2.9) rectangle (\b,3.6);
    \draw[outline,alignblue] (\a,2.9) rectangle (\b,3.6);
    \node[text=alignblue] at ({(\a+\b)/2},3.25) {$d_{\j}$};
  }
  \node[text=alignblue,font=\footnotesize] at (6.5,3.95) {1. Select recomputed tokens};
  \draw[guide] (4,2.9) -- (4,1.4);
  \draw[guide] (9,2.9) -- (9,1.4);
  \draw[black!45] (0,1.8) -- (12,1.8);
  \fill[alignbluefill] (4,1.67) rectangle (9,1.93);
  \draw[outline,alignblue] (4,1.67) rectangle (9,1.93);
  \foreach \i in {0,4,9,12} {
    \draw[black!55] (\i,1.7) -- (\i,1.58);
    \node[font=\scriptsize,anchor=north] at (\i,1.56) {\i};
  }
  \node[font=\footnotesize] at (6.5,2.3) {2. Merge into source span $[4,9)$};
  \foreach \a/\b/\j in {0/3/1,10/12/4} {
    \fill[black!3] (\a,-0.1) rectangle (\b,0.8);
    \draw[outline,black!55] (\a,-0.1) rectangle (\b,0.8);
    \node[font=\footnotesize] at ({(\a+\b)/2},0.53) {$t_{\j}$};
    \node[font=\scriptsize] at ({(\a+\b)/2},0.17) {$[\a,\b)$};
  }
  \foreach \a/\b/\j in {3/6/2,6/10/3} {
    \fill[alignorangefill] (\a,-0.1) rectangle (\b,0.8);
    \draw[outline,alignorange] (\a,-0.1) rectangle (\b,0.8);
    \node[font=\footnotesize,text=alignorange] at ({(\a+\b)/2},0.53) {$t_{\j}$};
    \node[font=\scriptsize,text=alignorange] at ({(\a+\b)/2},0.17) {$[\a,\b)$};
  }
  \draw[->,alignorange,line width=0.65pt] (4.5,1.28) -- (4.5,0.9);
  \draw[->,alignorange,line width=0.65pt] (8,1.28) -- (8,0.9);
  \node[text=alignorange,font=\footnotesize] at (6.5,-0.48)
    {3. Include both overlapping target tokens};
  \node at (6,-1.15)
    {Selector selection: $2/5$ \quad $\longrightarrow$ \quad Target recomputation: $2/4=50\%$};
\end{tikzpicture}
\endgroup
\caption{\textbf{Mapping selection through shared text.}
Illustrative token boundaries; all four target tokens are eligible
($|\mathcal R|=4$). The two selected selector tokens cover $[4,9)$.
Both overlapping target tokens are recomputed in full, including their
boundary portions outside the selected span. Each target token counts once.}
\label{fig:tokenizer-alignment}
\end{figure}

The selector chooses text regions; the target recomputes its own tokens
covering those regions. Figure~\ref{fig:tokenizer-alignment} illustrates
this transfer. All cached and recomputed KV states belong to the target.

\paragraph{A common text coordinate system.}
Let $\mathcal T$ be the serialized source text of the assembled prompt $X$, and
let $L$ be its length in a fixed offset unit, either bytes or characters.
All offsets below refer to this same text and unit, before any
tokenizer-specific normalization. Let $n$ be the number of target tokens
in $X$, and let $\mathcal J_{\mathrm d}\subseteq\{1,\ldots,n_{\mathrm d}\}$
index the assembled cached selector tokens with valid source-text offsets.
For $j\in\mathcal J_{\mathrm d}$, write $D_j=[a_j,b_j)$; for an eligible
target position $i\in\mathcal R\subseteq\{1,\ldots,n\}$, write
$E_i=[c_i,d_i)$, with
$0\leq a_j<b_j\leq L$ and $0\leq c_i<d_i\leq L$.
These intervals describe text covered by tokens, not token indices or
vocabulary IDs.

Target offsets are obtained for the complete prompt. Selector offsets
refer to the tokens that produced the cached keys. If a cached chunk
occurrence begins at offset $o_g$ in $\mathcal T$ and its selector token has
chunk-local interval $[\hat a_j,\hat b_j)$, its assembled interval is
$D_j=[o_g+\hat a_j,o_g+\hat b_j)$. Each occurrence receives its own
offset, even when identical text appears more than once. Any offsets
reported against normalized text must first be mapped back to $\mathcal T$,
including whitespace. Retokenizing the concatenated prompt with the
selector or searching for decoded substrings would not, in general,
recover the correspondence to the cached keys.

\paragraph{Overlap relation and candidate mapping.}
Define the many-to-many correspondence between target and selector tokens by
\begin{equation}
 \mathsf O_{ij}
 =\mathbf 1\!\left[\max(c_i,a_j)<\min(d_i,b_j)\right],
 \qquad i\in\mathcal R,\ j\in\mathcal J_{\mathrm d}.
 \label{eq:alignment-overlap}
\end{equation}
Thus $\mathsf O_{ij}=1$ exactly when $E_i$ and $D_j$ share a nonempty
source-text interval. Intervals that only meet at an endpoint do not
match. The relation permits one token to overlap several tokens from the
other tokenizer; it does not require equal token boundaries or a
one-to-one vocabulary mapping. The eligible selector positions are
\begin{equation}
 B_{\mathcal R}=\bigcup_{i\in\mathcal R}E_i,
 \qquad
 \mathcal R_{\mathrm d}
 =\{j\in\mathcal J_{\mathrm d}:D_j\cap B_{\mathcal R}\neq\emptyset\}
 =\{j\in\mathcal J_{\mathrm d}:\exists i\in\mathcal R,\ \mathsf O_{ij}=1\}.
 \label{eq:alignment-candidates}
\end{equation}
The offset-based procedure assumes every eligible target position has a
valid interval and at least one overlapping cached selector token.
Positions without a reliable correspondence must be handled before
selection, as described below.

\paragraph{Transferring the selected regions.}
The selector scores cached keys using Equation~(\ref{eq:draft-selection});
the task text $\tau$ is tokenized separately for query prefill.
For $0<\rho<1$, top-$k$ selection returns
$I_{\mathrm d}\subseteq\mathcal R_{\mathrm d}$ with
$k=\lfloor\rho|\mathcal R_{\mathrm d}|\rfloor$. Transfer this selection by
\begin{equation}
 B_{\mathrm{sel}}=\bigcup_{j\in I_{\mathrm d}}D_j,
 \qquad
 I=\{i\in\mathcal R:E_i\cap B_{\mathrm{sel}}\neq\emptyset\}
  =\{i\in\mathcal R:\exists j\in I_{\mathrm d},\ \mathsf O_{ij}=1\}.
 \label{eq:alignment-selection}
\end{equation}
Overlapping or adjacent selected intervals may be merged without changing
$B_{\mathrm{sel}}$; gaps between them are not filled by the matching step.
Each matched target token is selected once and recomputed in full,
including any part outside $B_{\mathrm{sel}}$. Restricting $I$ to
$\mathcal R$ prevents a selector token that straddles an eligibility
boundary from selecting an ineligible target position.
In Figure~\ref{fig:tokenizer-alignment}, $[4,7)$ and $[7,9)$ merge into
$[4,9)$, selecting $t_2$ and $t_3$.

Algorithm~\ref{alg:cross-tokenizer-mapping} specifies the two alignment
steps used by Algorithm~\ref{alg:kv-reuse}. Its pairwise overlap tests
express the matching rule directly; the relation need not be materialized
as a dense matrix. For fixed candidate sets and offsets, enlarging
$I_{\mathrm d}$ can only enlarge $I$.

\begin{algorithm}[!htbp]
\caption{Cross-tokenizer selection through source-text overlap}
\label{alg:cross-tokenizer-mapping}
\small
\begin{algorithmic}[1]
\Require Eligible target positions $\mathcal R$ with intervals $E_i=[c_i,d_i)$;
valid cached selector intervals $D_j=[a_j,b_j)$, $j\in\mathcal J_{\mathrm d}$;
scores $s_\phi$; requested ratio $\rho\in[0,1]$
\Ensure Selected target positions $I\subseteq\mathcal R$
\Statex \textit{Precondition:} Offsets use the same source text and unit;
each $i\in\mathcal R$ overlaps at least one valid selector interval.
\If{$\mathcal R=\emptyset$ or $\rho=0$}
  \State \Return $\emptyset$
\EndIf
\If{$\rho=1$}
  \State \Return $\mathcal R$
\EndIf
\State $\mathcal R_{\mathrm d}\gets\emptyset$ \Comment{\textsc{AlignToSelector}}
\For{each $j\in\mathcal J_{\mathrm d}$}
  \If{$\exists i\in\mathcal R:\max(c_i,a_j)<\min(d_i,b_j)$}
    \State $\mathcal R_{\mathrm d}\gets\mathcal R_{\mathrm d}\cup\{j\}$
  \EndIf
\EndFor
\State $k\gets\lfloor\rho|\mathcal R_{\mathrm d}|\rfloor$
\State $I_{\mathrm d}\gets\Call{TopK}{s_\phi,\mathcal R_{\mathrm d},k}$
\State $B_{\mathrm{sel}}\gets\Call{MergeIntervals}{\{D_j:j\in I_{\mathrm d}\}}$
  \Comment{Merge overlap or adjacency; preserve gaps}
\State $I\gets\emptyset$ \Comment{\textsc{AlignToTarget}}
\For{each $i\in\mathcal R$}
  \If{$\exists [u,v)\in B_{\mathrm{sel}}:\max(c_i,u)<\min(d_i,v)$}
    \State $I\gets I\cup\{i\}$ \Comment{Select the whole token, once}
  \EndIf
\EndFor
\State \Return $I$
\end{algorithmic}
\end{algorithm}

\paragraph{Control tokens and cache boundaries.}
Tokens with no nonempty source-text interval, including model-specific
control tokens and prompt wrappers, cannot be matched by
Equation~(\ref{eq:alignment-overlap}). They require an explicit role or
segment correspondence outside this interval-based procedure. A target
position lacking a reliable correspondence is conservatively assigned to
$\mathcal U$ and excluded from $\mathcal R$; mandatory and uncached
positions are also in $\mathcal U$. If assembling chunks changes a target
token's identity at a boundary, its old KV row is incompatible, so that
position likewise enters $\mathcal U$ before selection.
The sets $\mathcal U$ and $\mathcal R$ are disjoint. Text-span alignment
transfers a selection mask only: it neither transfers selector KV states
to the target nor replaces RoPE correction of compatible target keys.

\paragraph{Realized recomputation ratio.}
The requested $\rho$ controls selector-side top-$k$ selection. Different token
boundaries and boundary coverage can change the resulting target count, so
the reported ratio for a nonempty candidate set is
\begin{equation}
 \rho_{\mathrm{target}}=\frac{|I|}{|\mathcal R|},
 \qquad
 |\mathcal S|=|\mathcal U|+|I|.
 \label{eq:alignment-ratio}
\end{equation}
Neither $|I_{\mathrm d}|/|\mathcal R_{\mathrm d}|$ nor the requested
$\rho$ substitutes for this realized target-token ratio. In
Figure~\ref{fig:tokenizer-alignment}, two of five selector tokens are selected
($40\%$), but the resulting two of four eligible target tokens give
$\rho_{\mathrm{target}}=50\%$. Mandatory and
uncached positions contribute to target prefill work but not to its
selective-recomputation denominator. At $\rho=0$, $I=\emptyset$;
at $\rho=1$, all eligible target positions are selected. When
$\mathcal R=\emptyset$, selection is skipped and the ratio is not applicable.

\FloatBarrier

\end{document}